\documentclass{llncs}
\usepackage{makeidx}  
\usepackage{subfigure}
\usepackage[dvipdfmx]{graphicx}
\usepackage{txfonts}
\usepackage{url}
\begin{document}
\frontmatter          
%
%
%
%
%
\title{A Novel Approach of Set-Based Particle Swarm Optimization
with Memory State}
\titlerunning{Set-Based Particle Swarm Optimization}
%
\author{Michiharu Maeda\inst{1} \and Takahiro Hino\inst{2}
}
\authorrunning{Michiharu Maeda and Takahiro Hino}
%
\tocauthor{Michiharu Maeda and Takahiro Hino}
\institute{Fukuoka Institute of Technology, Fukuoka 811-0295, Japan\\
\email{maeda@fit.ac.jp}\\
\and
JFE Systems, Handa 475-8611, Japan}

\maketitle              
\begingroup
\renewcommand\thefootnote{}%
\footnote{\noindent
This is a post-peer-review, pre-copyedit version of a paper published in
\textit{Multi-disciplinary Trends in Artificial Intelligence (MIWAI 2017)}, Lecture Notes in Computer Science (LNAI), vol. 10607.
The final authenticated version is available online at: \url{https://doi.org/10.1007/978-3-319-69456-6_36}}
\addtocounter{footnote}{-1}%
\endgroup

\begin{abstract}
This paper presents a novel approach of
set-based particle swarm optimization with memory state
for solving traveling salesman problem.
Particle swarm optimization achieves the social model
of bird flocking and fish schooling
and solves continuous optimization problem.
Set-based particle swarm optimization functions in discrete space
by using a set
and solves combinatorial optimization problem
with successfully applying to the large-scale problem. 
Our approach selects the best position among different positions
from the current generation for creating a solution according to a velocity.
In order to show the effectiveness of our approach,
numerical experiments are presented for traveling salesman problem
compared to existing algorithms.

\keywords{Set-based particle swarm optimization,
Discrete space,
Combinatorial optimization problem,
Traveling salesman problem.
}
\end{abstract}
\section{Introduction}
%
%
%
%

Particle swarm optimization (PSO) is
an evolutionary computation algorithm
\cite{PSO}.
When a particle finds the best solution,
PSO moves each particle in the swarm to the best solution.
Particles have a position and velocity.
The position is a solution
and the velocity is a vector of the difference
between the current position and the next position.
The application of PSO involves, 
for example,
fuzzy-neural network for voice controlled robot system
\cite{PSO1}
and reactive power
and voltage control considering voltage security assessment
\cite{PSO3}.
The traditional PSO algorithm is designed to work only in the continuous space.
Discrete particle swarm optimization (DPSO) operates in binary space
by using sigmoid function
\cite{DPSO}.
Memory binary particle swarm optimization (MBPSO)
is developed based on DPSO
\cite{MBPSO}.
MBPSO decides a position according
to the previous position,
in which mechanism is simple and effective.
MBPSO memorizes the position which is updated
according to a new defined velocity 
and shows superior results for discrete optimization problem. 
Set-based particle swarm optimization (SPSO)
operates in discrete space
\cite{SPSO}.
All arithmetic updates in the position and velocity are redefined by
the new operators and procedures.
SPSO can approximately solve the traveling salesman problem (TSP)
and is successful to apply to the large-scale problem comparatively.
TSP is one of combinatorial optimization problems
and searches for the shortest route that visits each city once and
returns to the origin city.
Max-min ant system (MMAS) is well-known for solving TSP in swarm intelligence
\cite{MMAS}.
For knapsack problem,
we suggested set-based particle swarm optimization
with memory state before this paper
\cite{hino}.

In this paper,
we present a novel approach of set-based particle swarm optimization
with memory state (SPSOMS) to decide the position
based on the previous position for solving traveling salesman problem.
Our approach selects the best position,
except for the current position,
among selectable sets
which are generated by velocities.
Experimental results are compared the proposed algorithm to
MMAS
and SPSO for six kinds of traveling salesman problems.
   
This paper is organized as follows.
In the next section,
traveling salesman problem and particle swarm optimization are described.
Section 3 presents set-based particle swarm optimization
with memory state.
Section 4 describes numerical experiments and results.
Finally,
section 5 summarizes conclusions.

\section{Preliminary}
\subsection{Particle swarm optimization}
Particle swarm optimization (PSO) is an optimization approach
that achieves the social model of bird flocking and fish schooling\cite{PSO}.
Swarms move to a particle which finds out the best solution.
Each particle has a position and velocity
which are a candidate solution and a vector
constructed the current position and the best position,
respectively.
Each particle stores the base position previously
encountered by itself and the best position of all particles.
The traditional PSO algorithm is operated by only continuance space.
The update rules of velocity and position of $i$-th particle are defined
as follows:
\begin{eqnarray}
v_{ij}^{k+1} &=&
w v_{ij}^k + c_1 r_1 (P_{ij} - x_{ij}^k) + c_2 r_2 (G_j - x_{ij}^k) \\
x_{ij}^{k+1} &=&
x_{ij}^k + v_{ij}^{k+1} \ \ \  (1 \leq i \leq n, 1 \leq j \leq d)
\end{eqnarray}
where $n$ is the number of particles
and $d$ is the number of dimension in search space.
$v_{ij}^k$ is the $i$-th particle's velocity in $j$-th dimension for $k$-th generation 
and $x_{ij}^k$ is the $i$-th particle's position in $j$-th dimension for $k$-th generation.
$P_{ij}$ in $j$-th dimension is the best position of $i$-th particle 
and $G_j$ in $j$-th dimension is the best position of all particles.
$c_1$, $c_2$, and $w$ are the positive coefficients.
$r_1$ and $r_2$ are random uniform values in [0.0, 1.0].
The procedure of PSO algorithm is described as follows:
\begin{description}
\item[Step 1] Initialize the positions and velocities.
\item[Step 2] Evaluate the fitness of current position for each particle.
\item[Step 3] Update the best position for each particle.
\item[Step 4] Update the best position of all particles.
\item[Step 5] Update the velocity according to Eq. (1).
\item[Step 6] Update the position according to Eq. (2).
\item[Step 7] If the current iteration is equal to the maximum number, then terminate,
otherwise go to step 2.
\end{description}

\begin{figure}[ht]
\centering
\includegraphics[width=7cm]{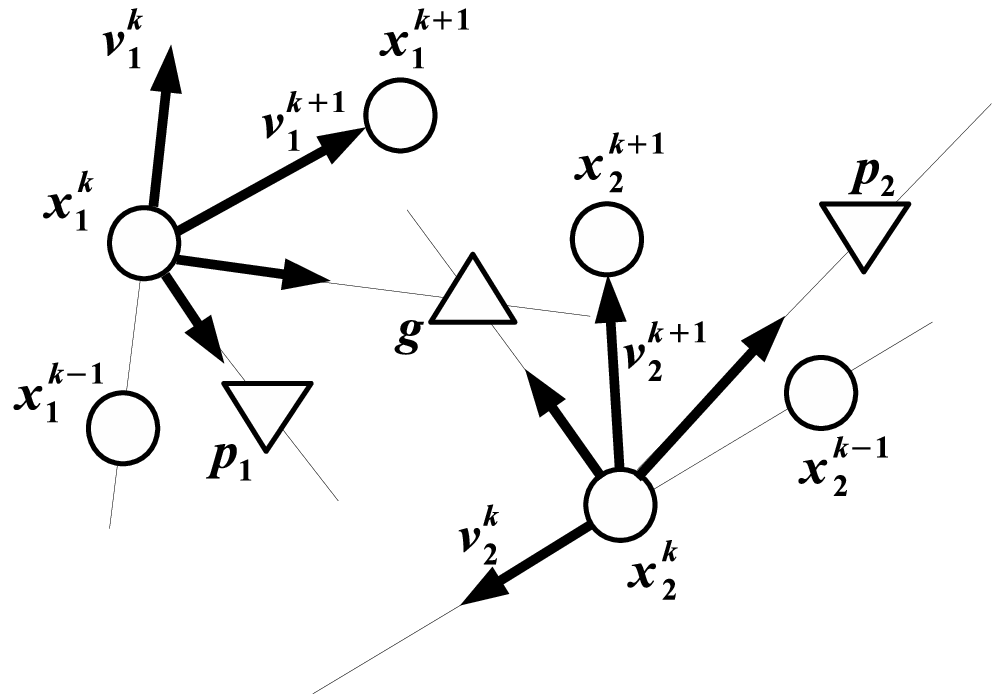}%
\caption{Search concept of PSO}
\label{fig:PSO}
\end{figure}

We show the search concept of PSO in Fig. \ref{fig:PSO}.
$x_i$ and $v_i$ are the position and velocity of $i$-th particle, respectively.
$p_i$ is the best position previously encountered by particle $i$
and $g$ is the best position of all particles.

\subsection{Discrete particle swarm optimization}
Discrete particle swarm optimization (DPSO) was proposed \cite{DPSO},
in which the position is used as bit sequence for discrete problem.
The velocity is the probability of real number for renewing the position.
The position of $i$-th particle is updated as follows:
\begin{eqnarray}
x_{ij}^{k+1} &= \left \{
\begin{array}{ll}
1 &\;\; (r < s(v_{ij}^{k+1})) \\
0 &\;\; ({\rm otherwise})
\end{array}
\right. 
\end{eqnarray} 
where $r$ is a uniform random value in [0.0, 1.0].
$s$ denotes a sigmoid function:
\begin{equation}
s(v_{ij}^{k+1}) = \frac{1}{1 + e^{-v_{ij}^{k+1}}}
\end{equation}
%

\subsection{Memory binary particle swarm optimization}
Memory binary particle swarm optimization (MBPSO) shows
a high quality for discrete optimization problem.
MBPSO decides a position according to the previous position \cite{MBPSO}.
The velocity of $i$-th particle is updated as follows:
\begin{equation}
v_{ij}^{k+1} = w v_{ij}^k + c_1 r_1 {\rm E}(p_{ij}, x_{ij}^k) + c_2 r_2 {\rm E}(g_j, x_{ij}^k)
\end{equation}
where E$(*,*)$ is defined as follows:
\begin{eqnarray}
{\rm E}(A,B) &= \left \{
\begin{array}{ll}
1 & \;\;(A = B) \\
-1 & \;\;({\rm otherwise})
\end{array}
\right. 
\end{eqnarray}

The position of $i$-th particle is updated as follows:
\begin{eqnarray}
x_{ij}^{k+1} &= \left \{
\begin{array}{ll}
x_{ij}^{k} &\;\; (r < s(v_{ij}^{k+1})) \\
\bar{x}_{ij}^{k} &\;\; ({\rm otherwise})
\end{array}
\right. 
\end{eqnarray}
where $v_{ij}^{k+1}$ represents the probability of particle $i$ in $j$-th dimension
to retain the current state.
{$\bar{x}_{ij}^{k}$ is the bit invert of ${x}_{ij}^{k}$.}

\begin{figure}[htb]
\begin{center}
\begin{tabular}{ccc}
\includegraphics[width=0.21\textwidth]{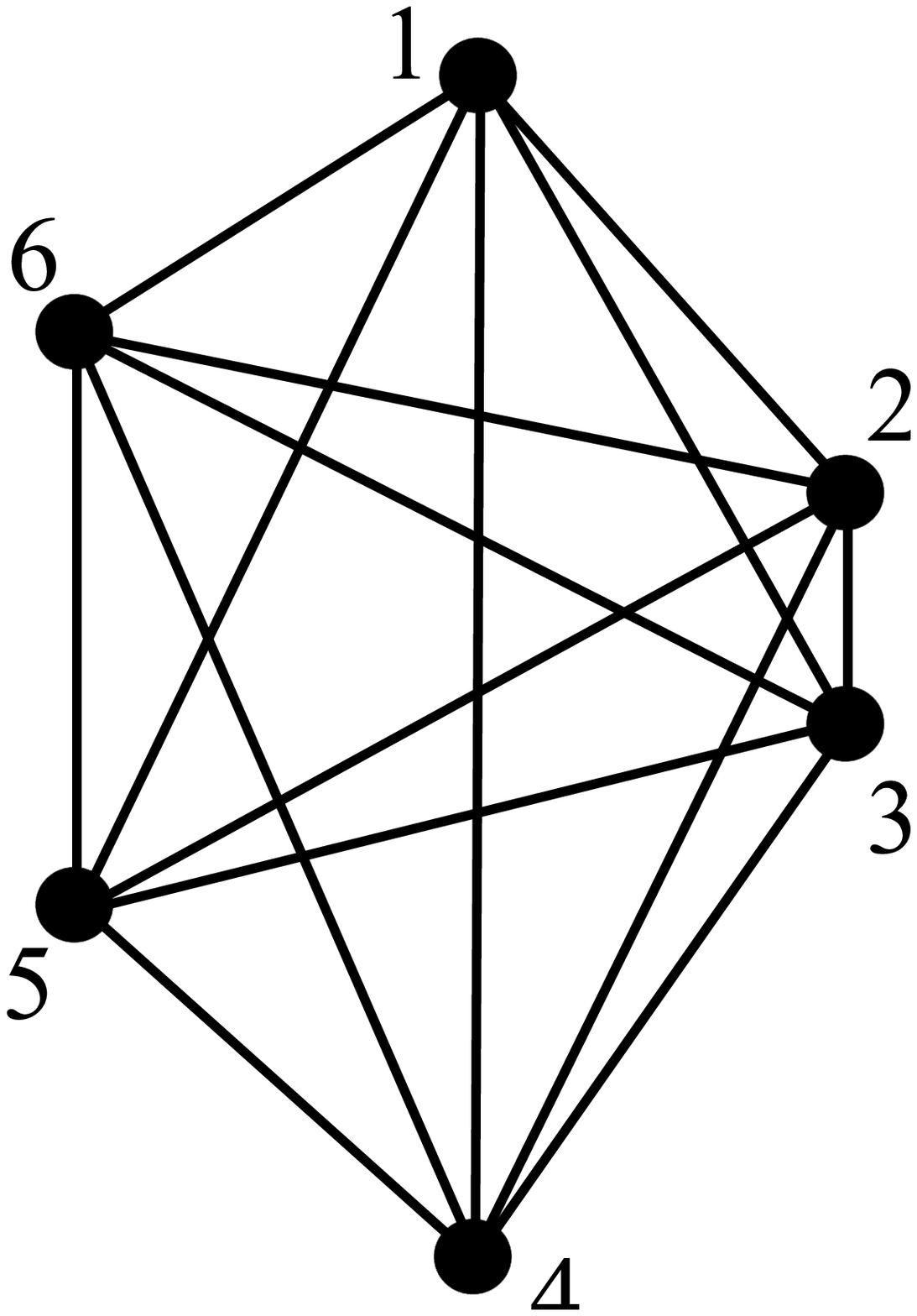} &
\includegraphics[width=0.21\textwidth]{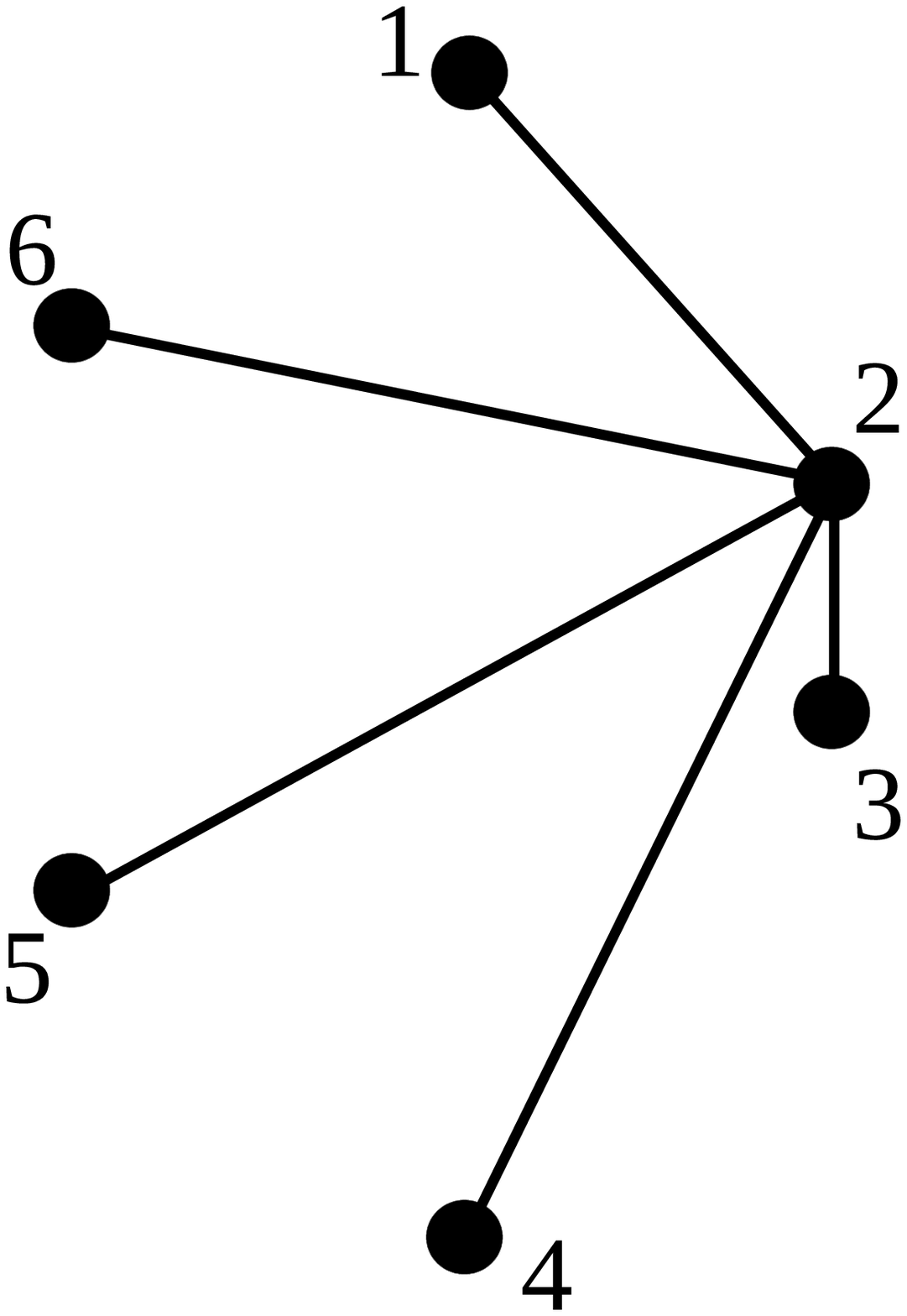} &
\includegraphics[width=0.21\textwidth]{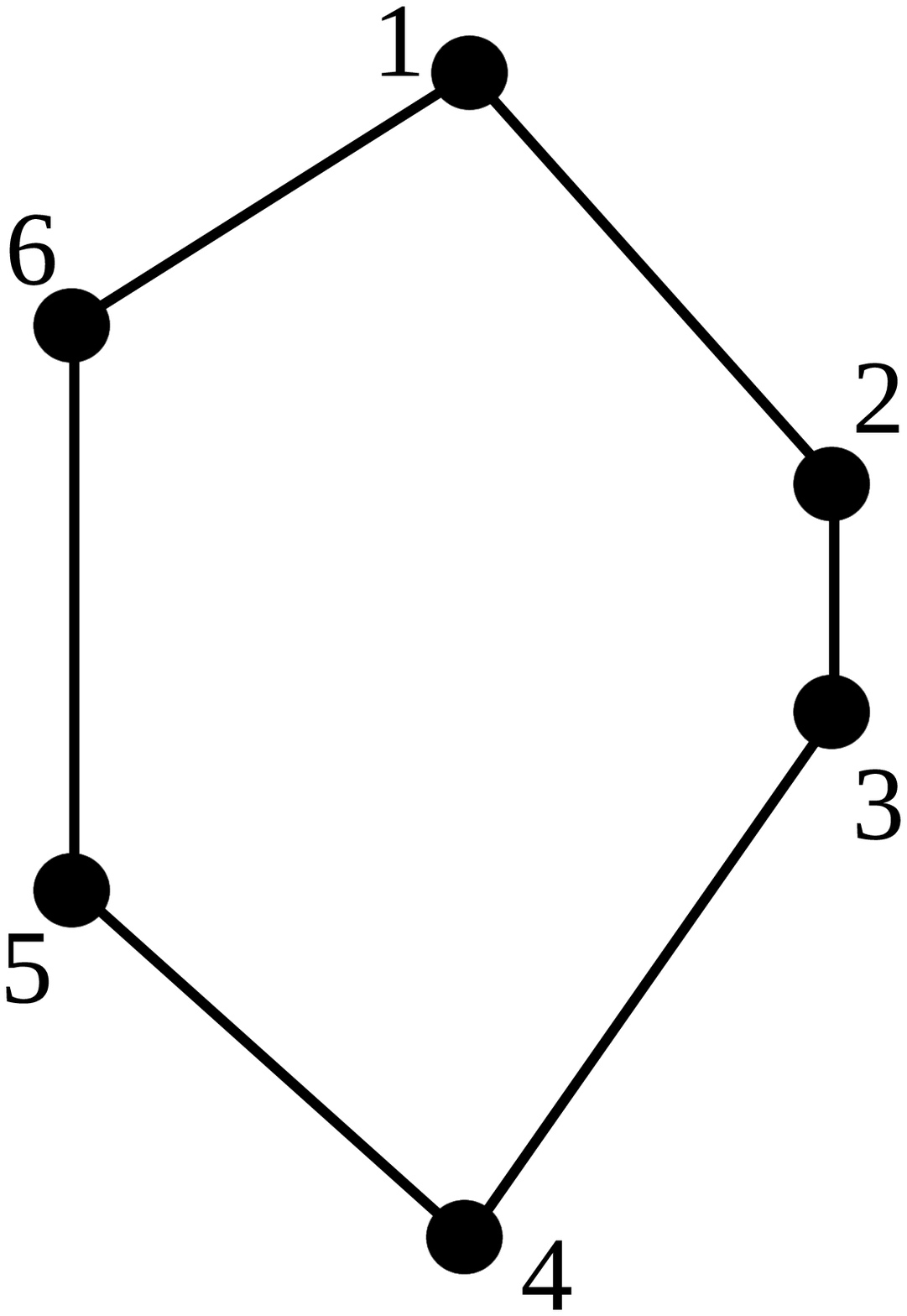}\\
(a) $E$ & (b) $E^2$ & (c) $X$
\end{tabular}
\end{center}
\caption{Example of universal set $E$, subset $E^2$, and position $X$ in TSP}
\label{fig:tspscheme}
\end{figure}

\subsection{Set-based particle swarm optimization}
Set-based particle swarm optimization (SPSO) operates
in discrete space \cite{SPSO}. 
SPSO can approximately solve combinatorial optimization problem
and is successful to apply to the large-scale problem comparatively. 
The position is a candidate solution and the velocity is a set with possibility
for the discrete optimization problem. 
All arithmetic operators and procedures in the position and velocity for the updating rule
are redefined by new operators and procedures. 

In SPSO for TSP,
a universal set $E$ is a collection of routes for all cities.
$E$ is illustrated as shown in Fig. \ref{fig:tspscheme} (a).
The circles are the locations of cities
and the lines are routes between two cities.

$E^n$ is a subset of the universal set $E$ for city $n$.
By way of example,
$E^2$ for city $2$ is illustrated in Fig. \ref{fig:tspscheme} (b).
Subset $E^2$ = \{(1,2), (2,3), (2,4), (2,5), (2,6)\} is described.

Position $X$ is a feasible solution
illustrated in Fig. \ref{fig:tspscheme} (c).
Position $X$ = \{(1,2), (1,6), (2,3), (3,4), (4,5), (5,6)\} is shown.

In SPSO,
the velocity is a set with possibility  defined as follows:
\begin{equation}
V = \{e / p(e) \mid e \in E\}
\end{equation}
where $E$ is a universal set of elements
and $V$ has a possibility $p(e)$ in $[0.0, 1.0]$ of each element $e \in E$.

The set with possibility of $i$-th particle is defined as follows:
\begin{equation}
V_i = \{e / p(e) \mid e \in E\}
\end{equation}
%
%

The set with possibility of $i$-th particle in $j$-th dimension
is defined as follows:
\begin{equation}
V_i^j = \{e / p(e) \mid e \in E^j\}
\end{equation}
%
%
where $E^j$ is a universal set of $j$-th dimension.

\begin{figure}[htb]
\begin{center}
\includegraphics[width=0.21\textwidth]{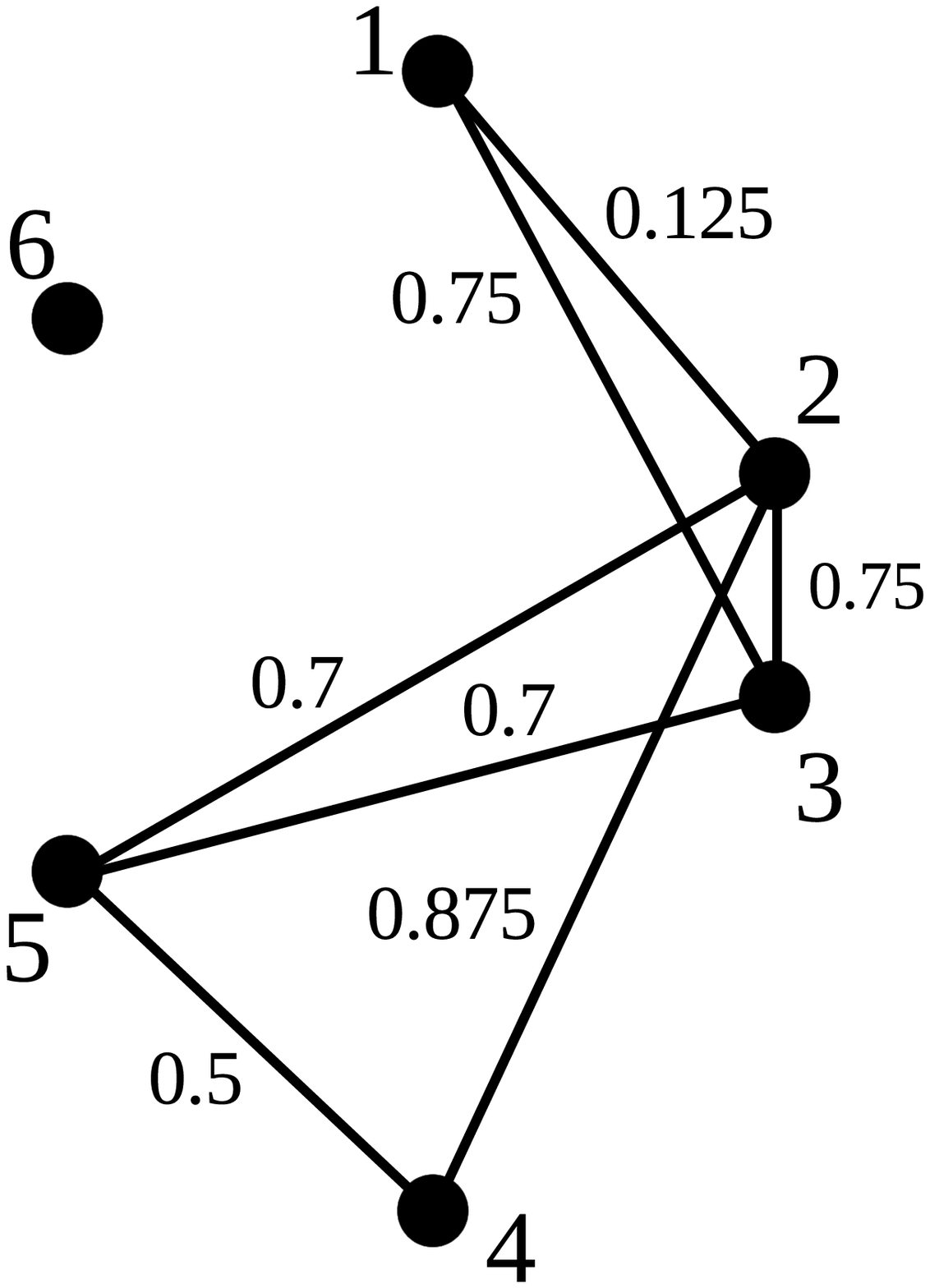}
\end{center}
\caption{Example of velocity}
\label{fig:V}
\end{figure}

\begin{figure}[htb]
\begin{center}
\begin{tabular}{cc}
\includegraphics[width=0.21\columnwidth]{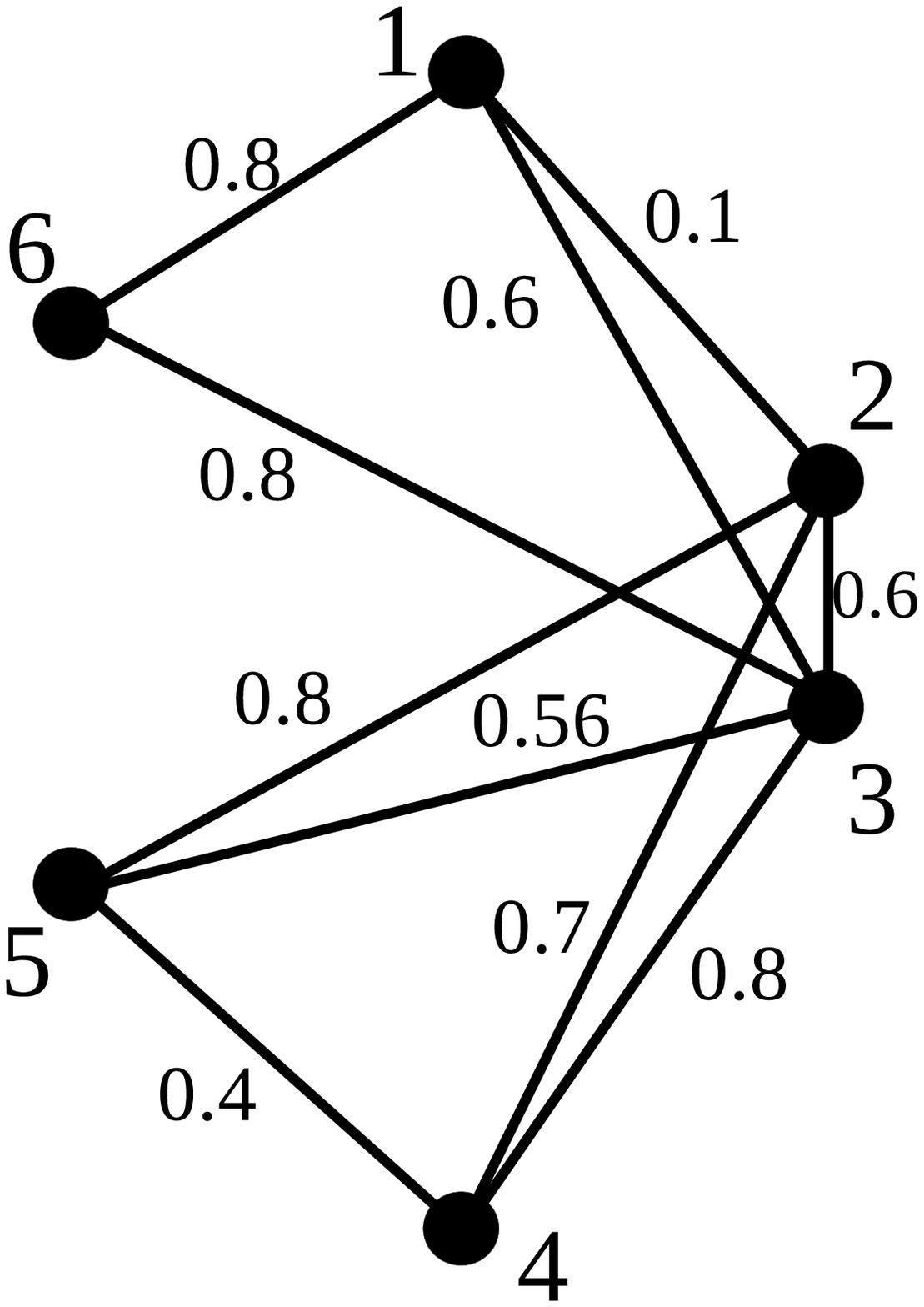} &
\includegraphics[width=0.21\columnwidth]{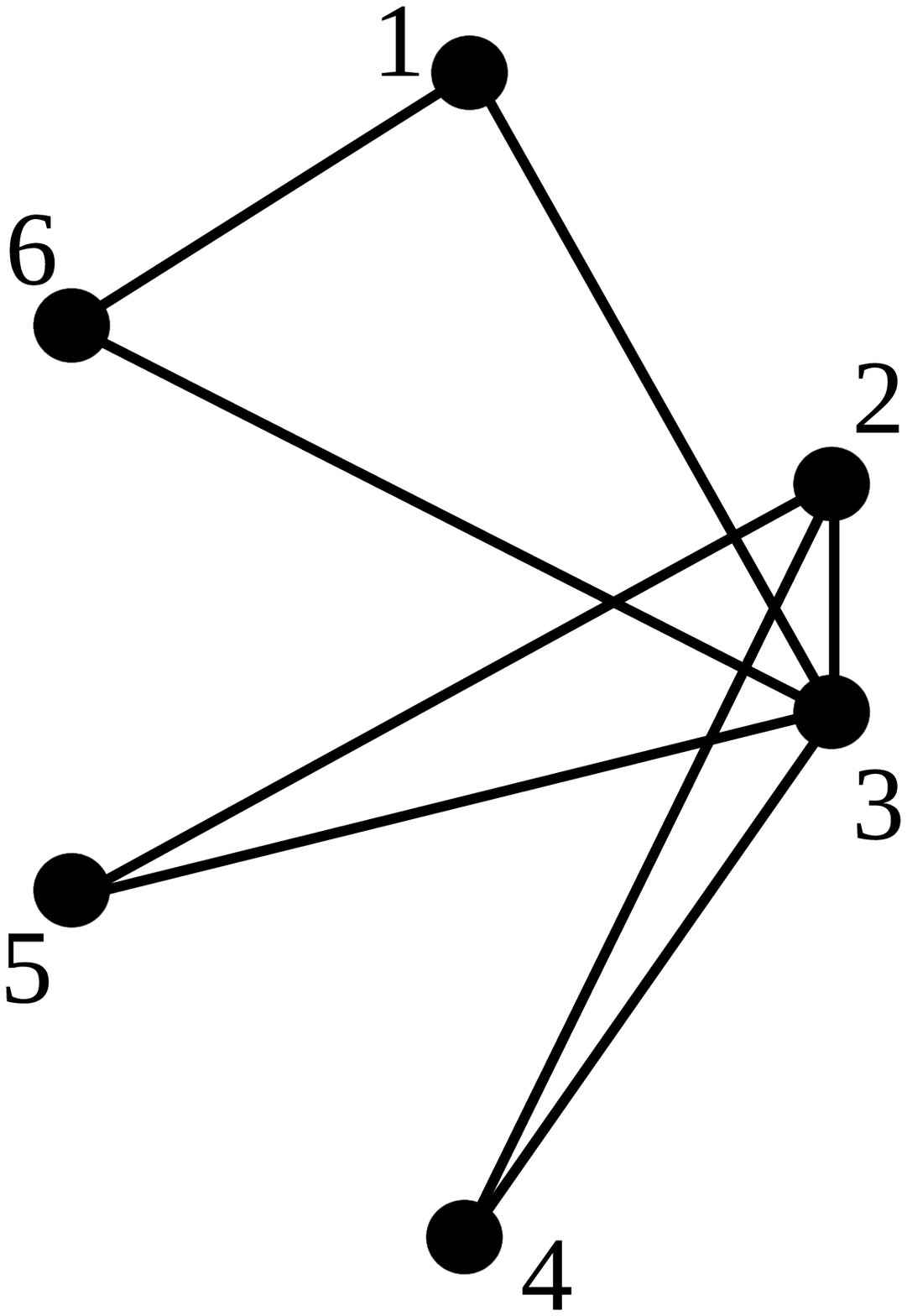} \\
(a) $V$ & (b) $K$
\end{tabular}
\end{center}
\caption{Example of generation $V$ to $K$}
\label{fig:aK}
\end{figure}

For explaining TSP,
for example,
we have velocity $V_i$ = \{(1, 2)/0.125, (1, 3)/0.75, (2, 3)/0.75, (2, 4)/0.875, 
(2, 5)/0.7, (3, 5)/0.7, (4, 5)/0.5\}.
The velocity $V_i$ in $j$-th dimension is shown as:
$V_i^1$ = \{ (1, 2)/0.125, (1, 3)/0.75 \}, $V_i^2$=\{(1, 2)/0.125, (2, 3)/0.75, (2, 4)/0.875,
(2, 5)/0.7\},
$V_i^3$ = \{(1, 3)/0.75, (2, 3)/0.75, (3, 5)/0.7\},
$V_i^4$ = \{(2, 4)/0.875, (4, 5)/0.5 \},
$V_i^5$ = \{(2, 5)/0.7, (3, 5)/0.7, (4, 5)/0.5\},
$V_i^6$ = $\phi$.
$V$ is illustrated in Fig. \ref{fig:V}.
The number near the line is a value of velocity.

At the beginning,
we explain the velocity update.
In SPSO,
the update rule is defined as follows:
\begin{equation}
V_i^j = w V_i^j + c_1 r_1 (P_{f_i(j)} - X_i^j)
\end{equation}
where $X_i^j$ is the position of $i$-th particle in $j$-th dimension.
The position is given by a crisp set.
$f_i$ ($j$) is adopted by the particle with high fitness for particle $i$
when two particle are randomly selected
\cite{CLPSO}.

\begin{figure}[htb]
\begin{center}
\begin{tabular}{ccc}
\includegraphics[width=0.21\textwidth]{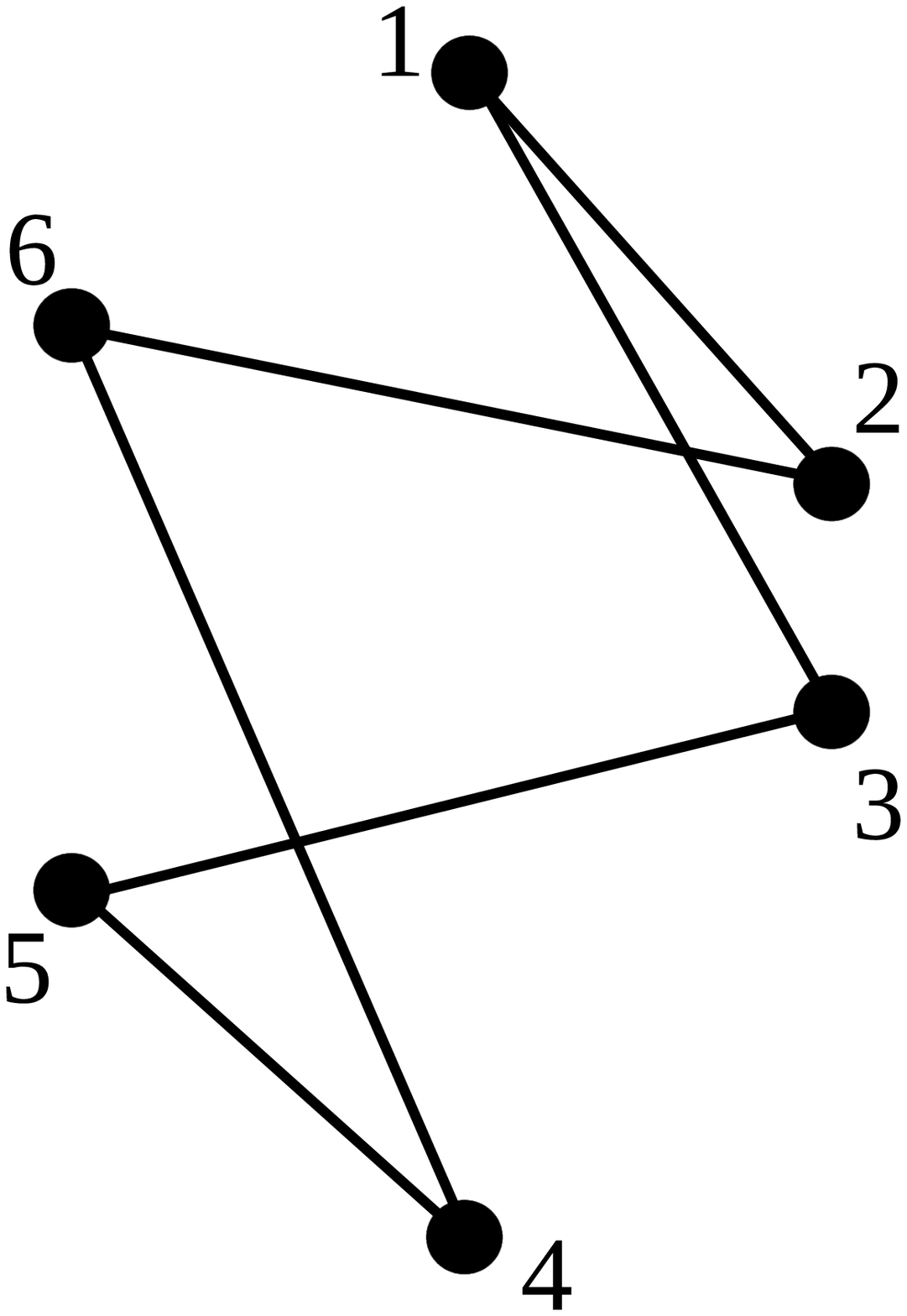} & &
\includegraphics[width=0.21\textwidth]{K.eps}\\
(a) $X$ & & (b) $K$ \\
\includegraphics[width=0.21\textwidth]{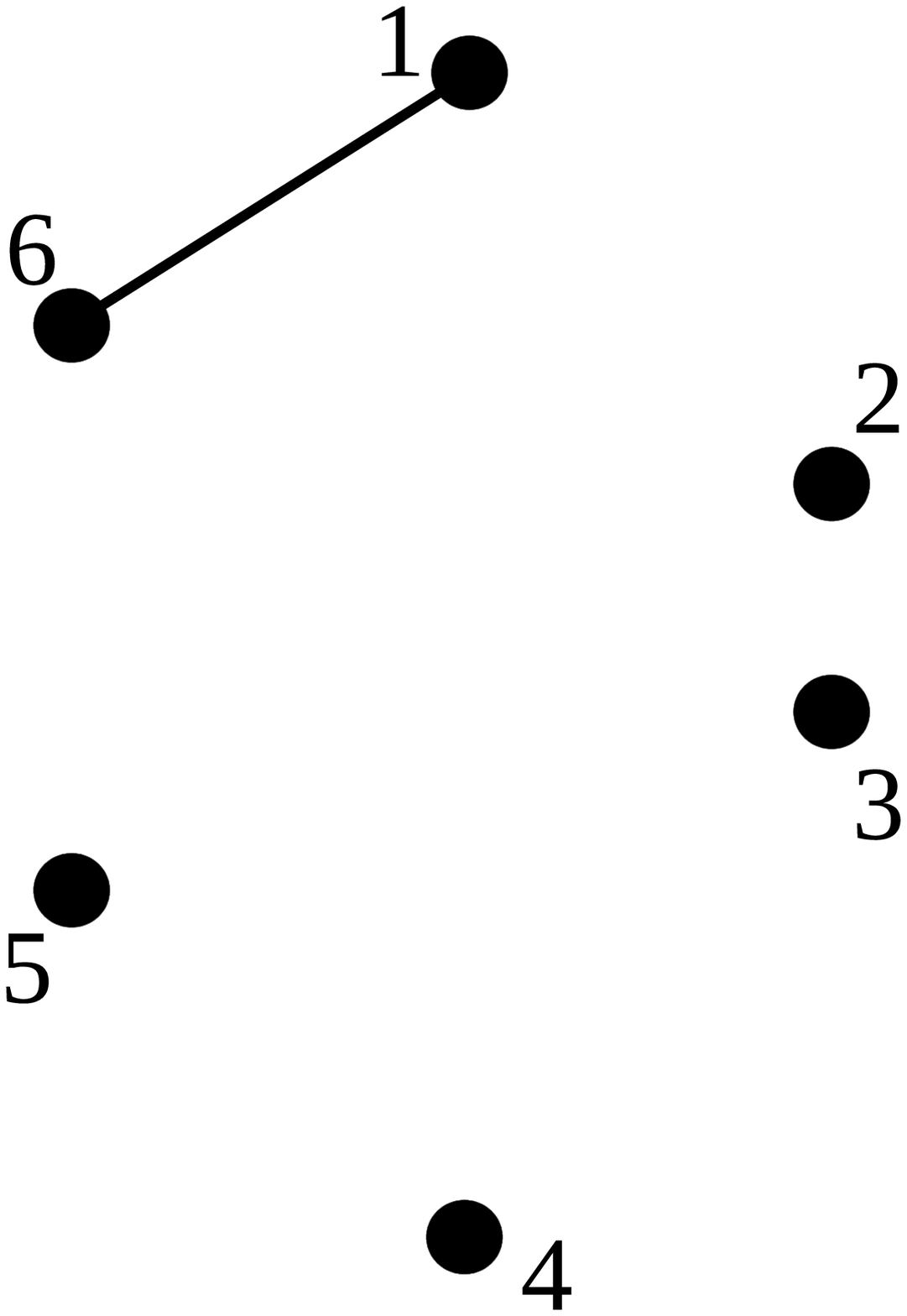} &
\includegraphics[width=0.21\textwidth]{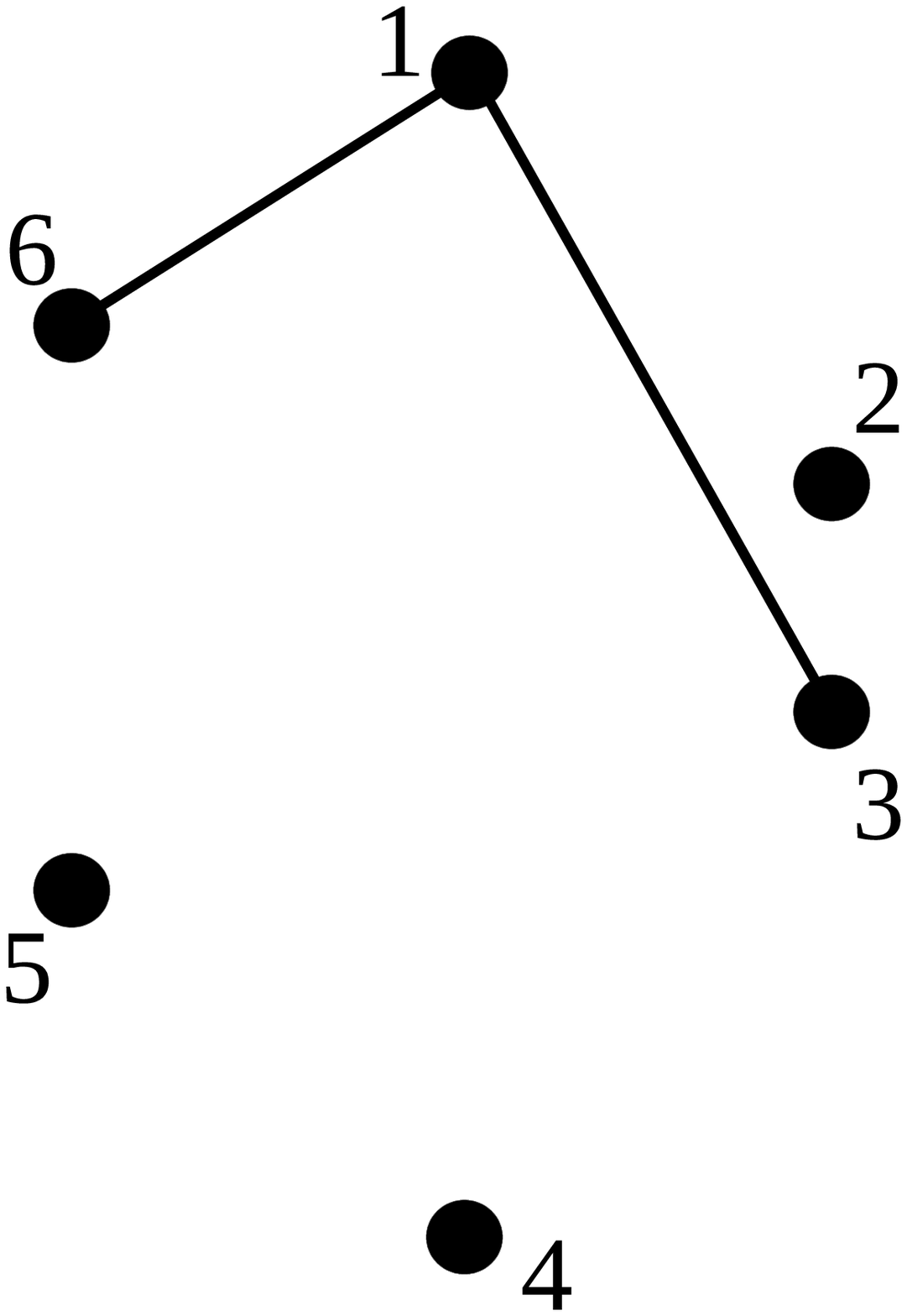} &
\includegraphics[width=0.21\textwidth]{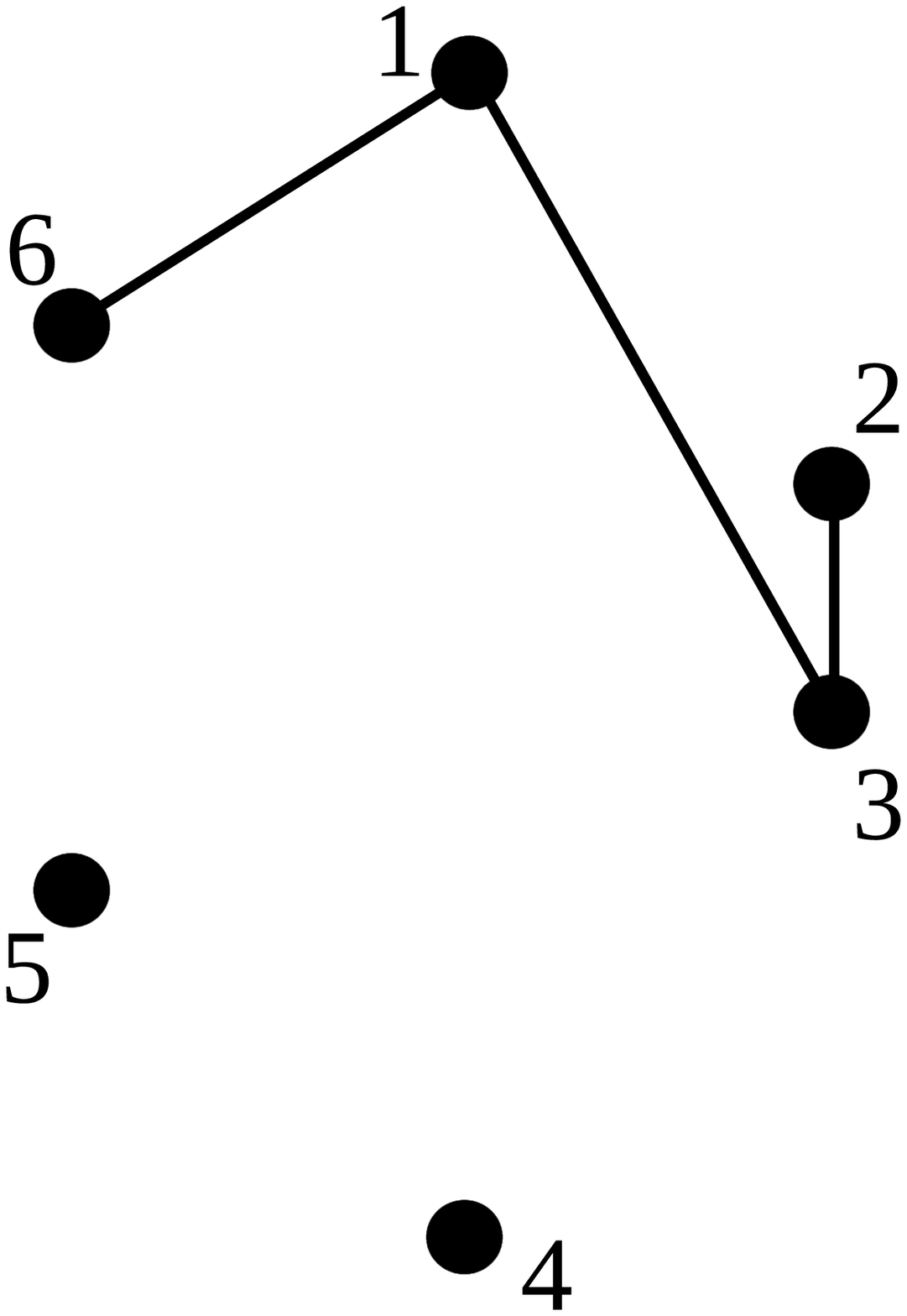}\\
(c) (1,6) in $K$ &
(d) (1,3) in $K$ &
(e) (2,3) in $K$ \\
\includegraphics[width=0.21\textwidth]{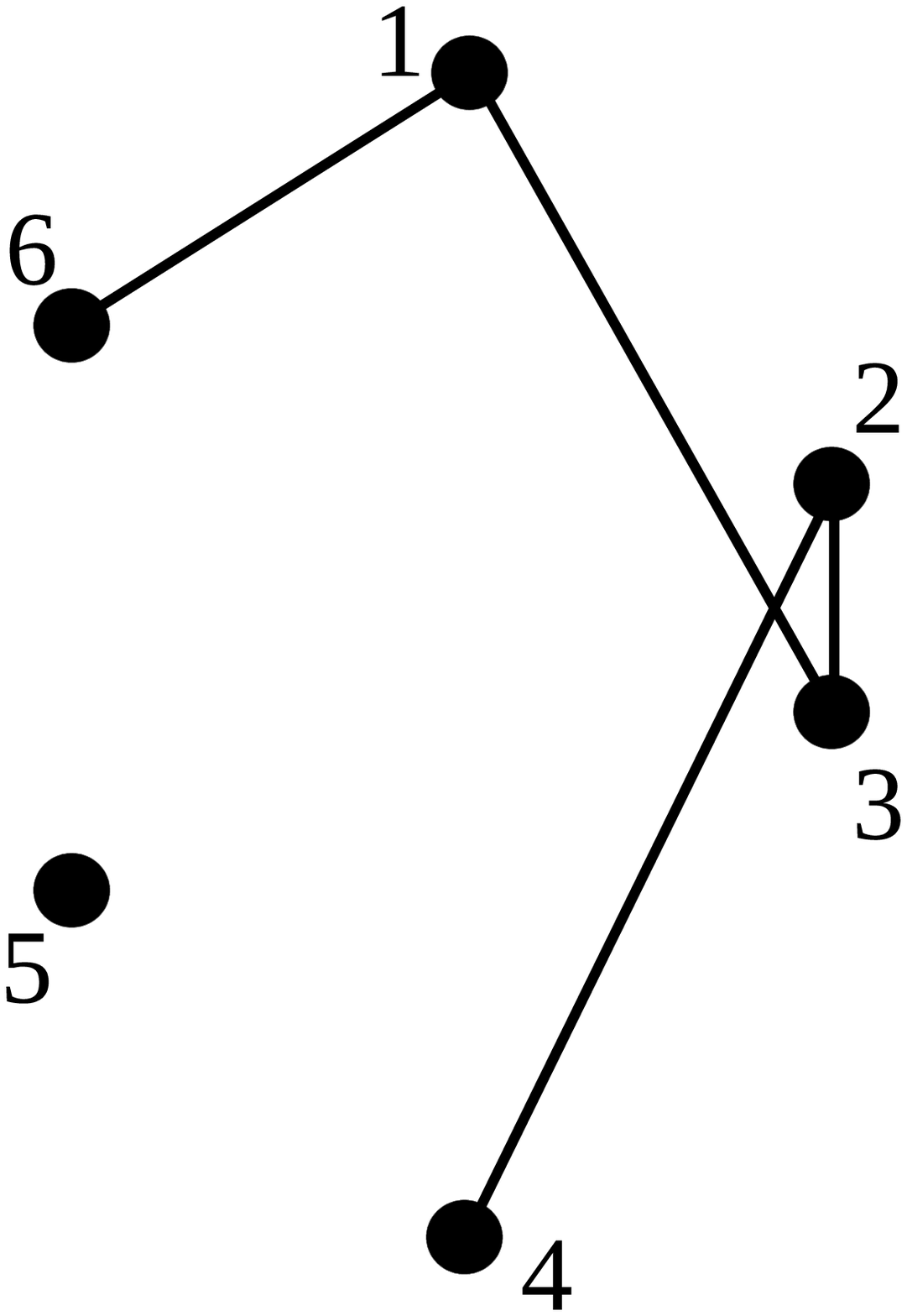} &
\includegraphics[width=0.21\textwidth]{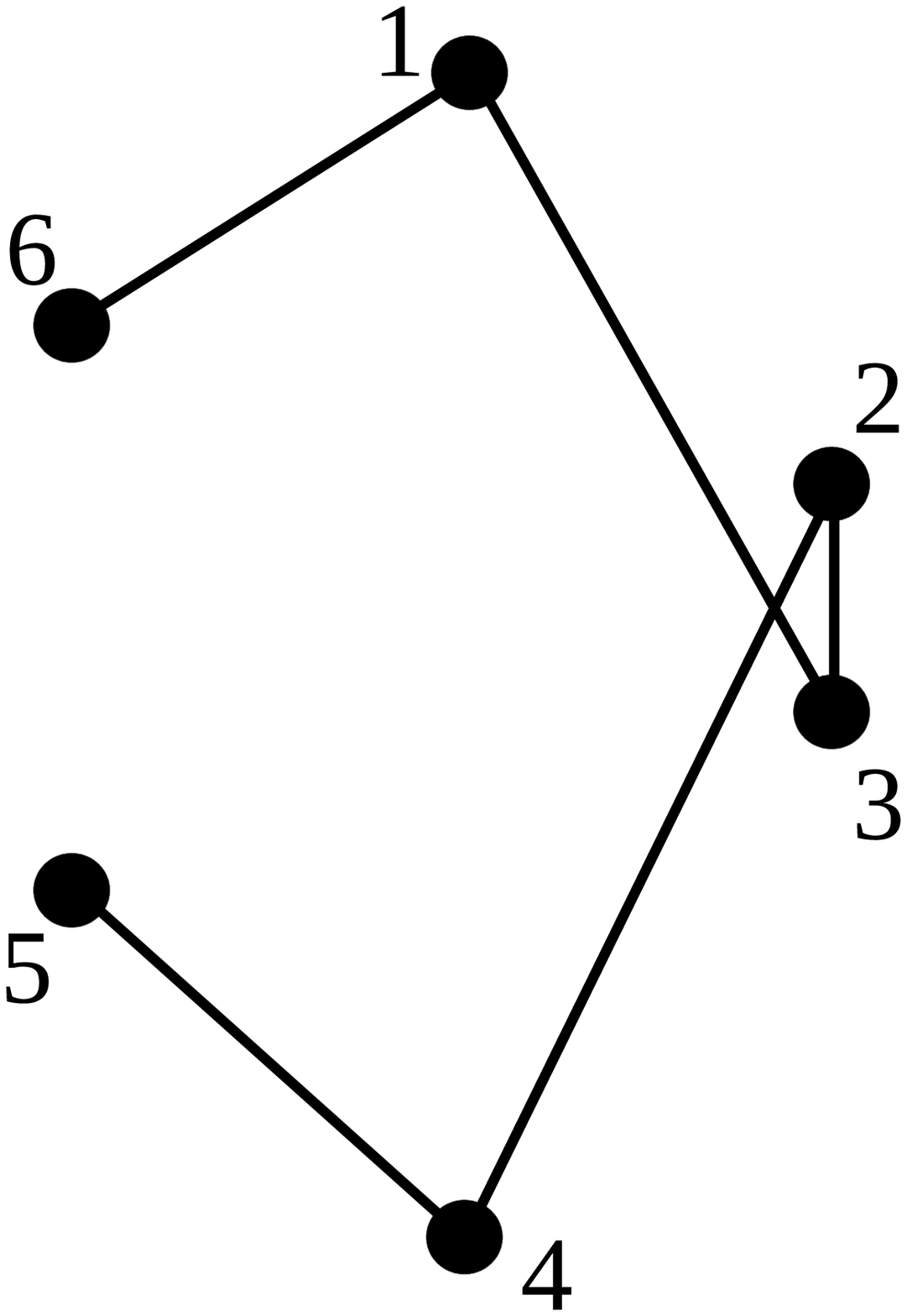} &
\includegraphics[width=0.21\textwidth]{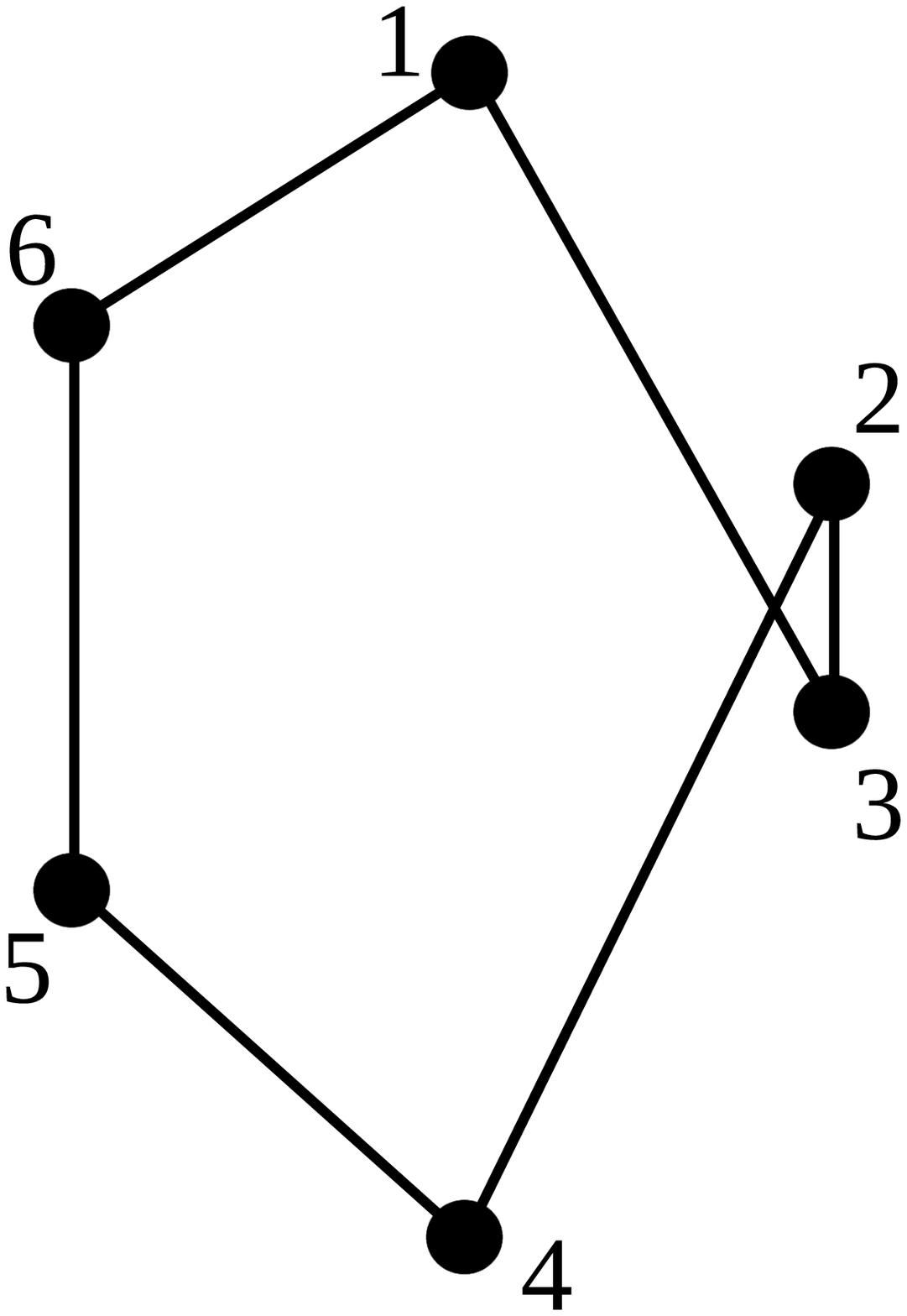}\\
(f) (2,4) in $K$ &
(g) (4,5) in $X$ &
(h) (5,6) (shortest)
\end{tabular}
\end{center}
\caption{Example of position update procedure in SPSO}
\label{fig:SPSOgenX}
\end{figure}

We define $K_i^j$
that keeps large possibility and converts a set with possibility to a crisp set.
$K_i^j$ of the $i$-th particle in $j$-th dimension is defined as follows:
\begin{equation}
K_i^j = \{ e \mid  e / p(e) \in V_i^j \;\;{\rm and}\;\; p(e) \geq \alpha_i \}
\end{equation} 
where $\alpha_i$ is a random value in [0.0,1.0] of $i$-th particle.
For example,
we suppose set $K$
in Fig. \ref{fig:aK}. 
If a random value and a set are $\alpha$ = 0.5 and 
$V$ = $\{$ (1, 2)/0.1, (1, 3)/0.6, (1, 6)/0.8, (2, 3)/0.6, (2, 4)/0.7, (2, 5)/0.8, (3, 4)/0.8, 
(3, 5)/0.56, (3, 6)/0.8, (4, 5)/0.4 $\}$,
then we have $K$ = $\{$(1, 3), (1, 6), (2, 3), (2, 4), (2, 5), (3, 4), (3, 5), (3, 6)$\}$.

The position in SPSO is updated as follows:
\def\spsotspruleone{(K_i^j \in \Omega^j)}
\def\spsotspruletwo{(K_i^j \notin \Omega^j \;{\rm and}\; X_i^{j,k} \in \Omega^j)}
\begin{equation}
X_i^{j,k+1}  = \left\{ \begin{array}{ll}
\{e \mid  d(e \in K_i^j \; {\rm and}\;e \in \Omega^j )\}
& (\spsotspruleone) \\
\{e \mid  d(e \in X_i^{j,k} \; {\rm and}\;e \in \Omega^j )\}
& (\spsotspruletwo) \\
\{e \mid d(e \in \Omega^j)\} & ({\rm otherwise})\\
\end{array} \right.
\end{equation}
where $d(*)$ selects the shortest path in given sets. 
$\Omega^j$ is selectable sets of $j$-th dimension.
$X_i^{j,k}$ is the position of $i$-th particle in $j$-th dimension at $k$-th generation.

\begin{figure}[htb]
\begin{center}
\begin{tabular}{cc}
\includegraphics[width=0.21\columnwidth]{V.eps} &
\includegraphics[width=0.21\columnwidth]{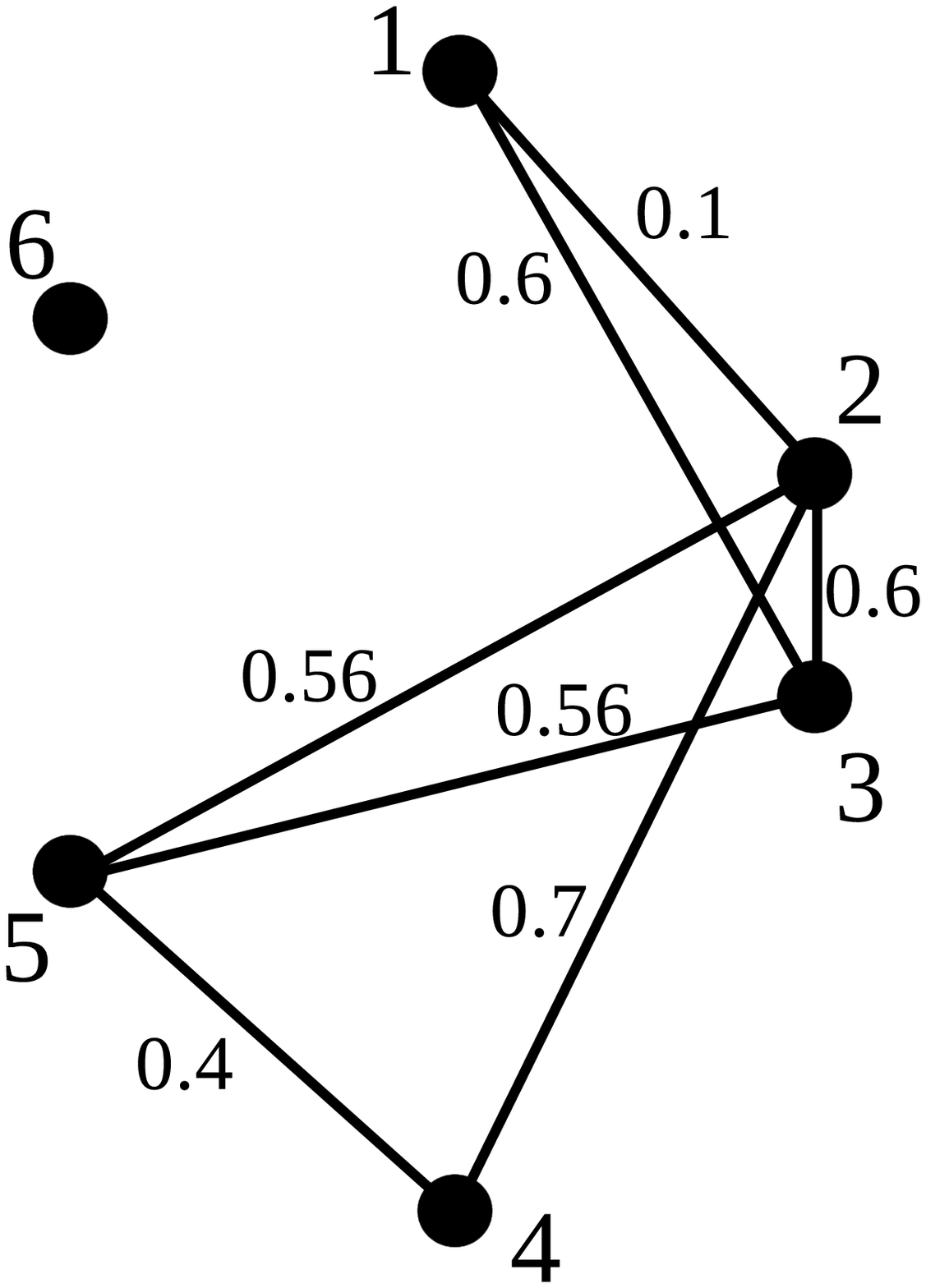}\\
(a) $V$ & (b) $w V$
\end{tabular}
\end{center}
\caption{Example of multiplication operator
for coefficient $w$ and set with possibility $V$.}
\label{fig:wV}
\end{figure}

\begin{figure}[htb]
\begin{center}
\begin{tabular}{ccc}
\includegraphics[width=0.21\textwidth]{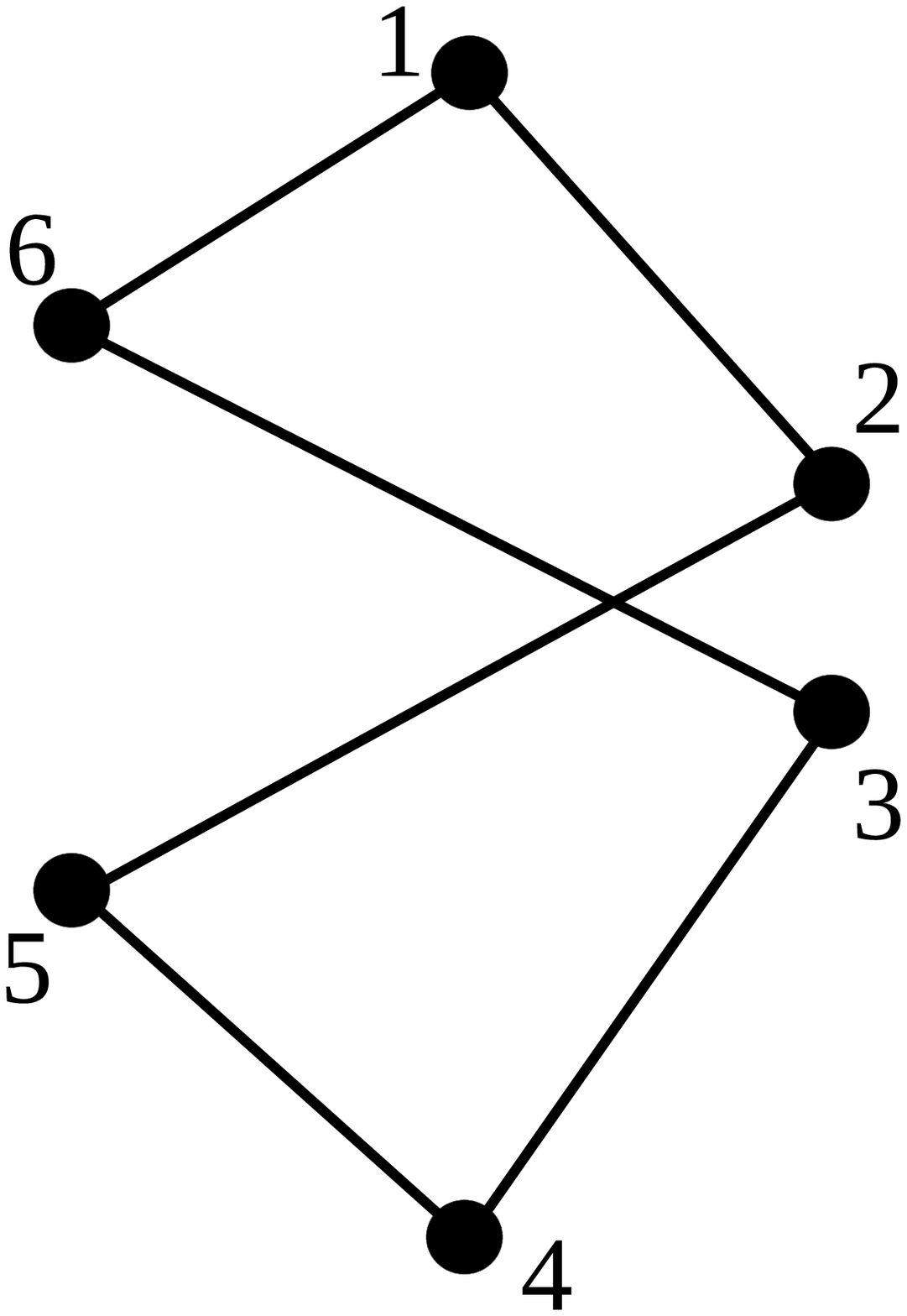} &
\includegraphics[width=0.21\textwidth]{X.eps} &
\includegraphics[width=0.21\textwidth]{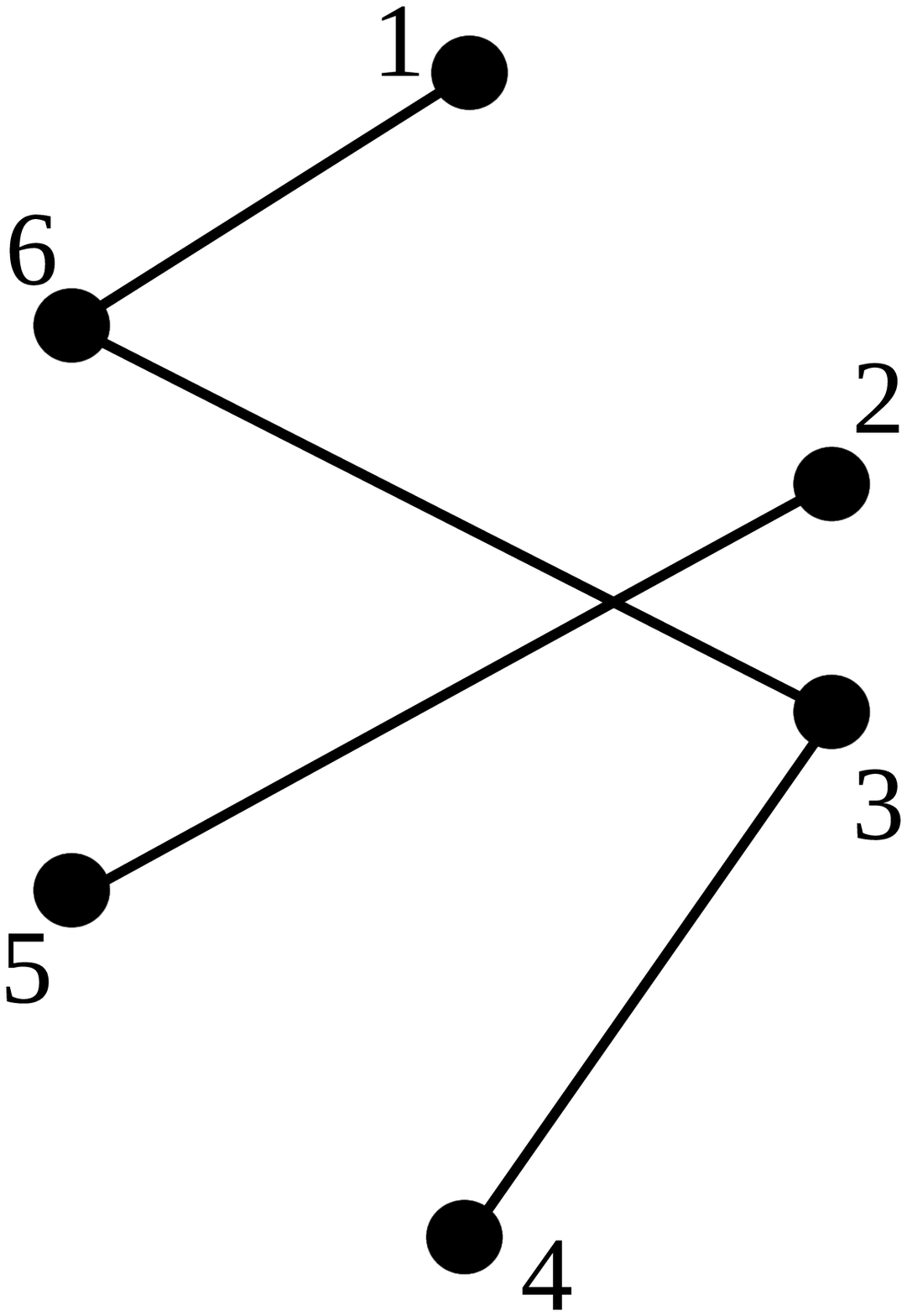}\\
(a) $P$ & (b) $X$ & (c) $P-X$
\end{tabular}
\end{center}  
\caption{Example of minus operator}
\label{fig:P-X}
\end{figure}

The update procedure in SPSO is described as follows:
\begin{description}
\item[Step 1] Select city $j$ randomly.
\item[Step 2] Generate selectable sets $\Omega^j$.

\item[Step 3] Update $X_i^j$ in accordance with the update rule.
\item[Step 4] If the closed path is completed, then terminate,
  otherwise select city $j$ randomly and go to step 2.

\end{description}

We show the construction concept of route for SPSOMS in Fig. \ref{fig:SPSOgenX}.
We assume that $X$ = \{(1,2), (1,3), (2,6), (3,5), (4,5), (4,6)\} and $K$
= \{(1,3), (1,6), (2,3), (2,4), (2,5), (3,4), (3,5), (3,6)\}
in (a) and (b), respectively.
(c) selected element (1,6) in $K$,
(d) selected element (1,3) in $K$,
(e) selected element (2,3) in $K$,
(f) selected element (2,4) in $K$,
(g) selected element (4,5) in $X$,
and (h) selected element (5,6) as the shortest path
are illustrated.

\begin{figure}[htb]
\begin{center}
\begin{tabular}{cc}
\includegraphics[width=0.21\columnwidth]{P-X.eps} &
\includegraphics[width=0.21\columnwidth]{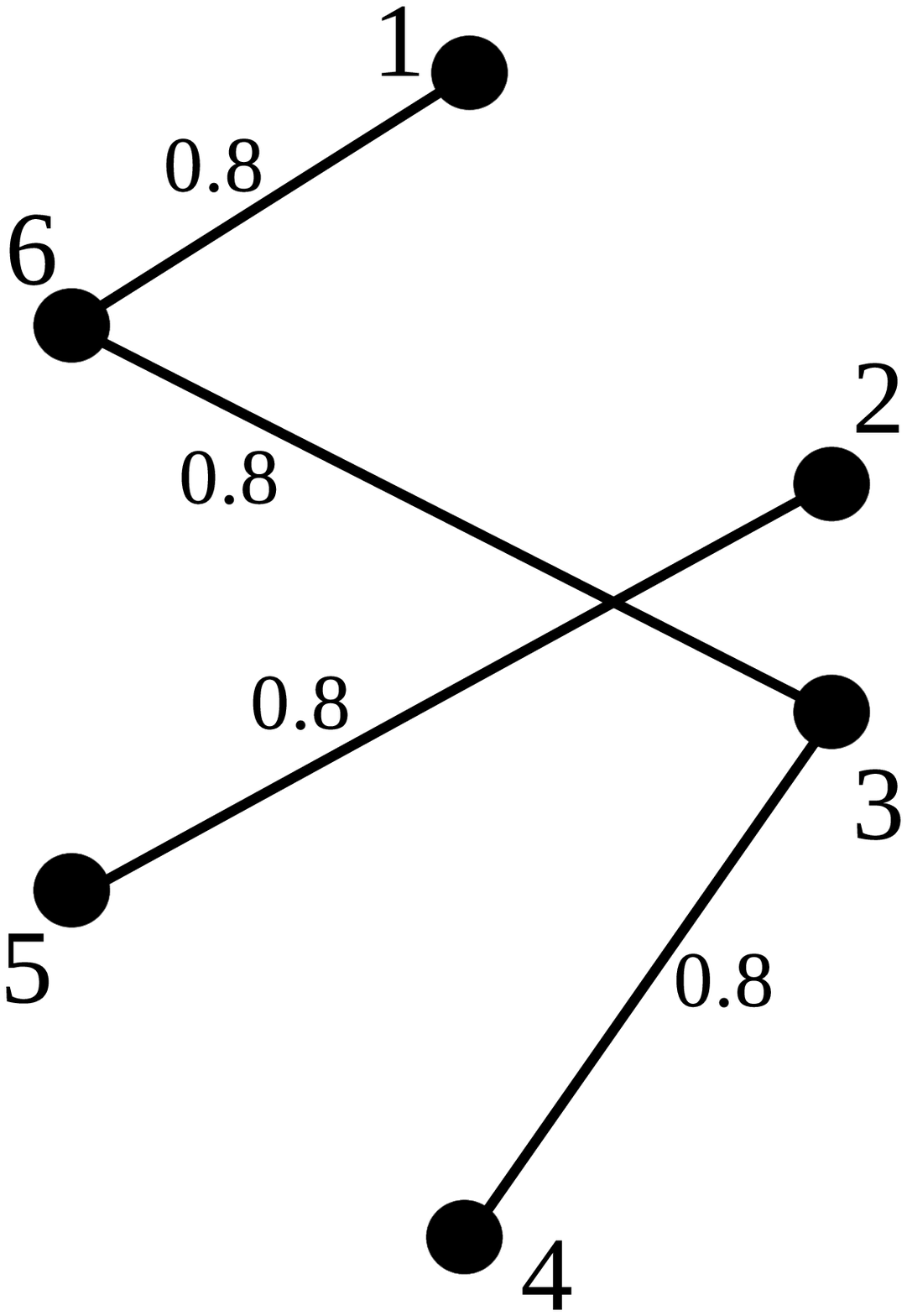} \\
(a) $P-X$ & (b) $c(P-X)$
\end{tabular}
\end{center}  
\caption{Example of multiplication operator for coefficient $c$ and set $P-X$}
\label{fig:cpx}
\end{figure}

\begin{figure}[htb]
\begin{center}
\begin{tabular}{ccc}
\includegraphics[width=0.21\columnwidth]{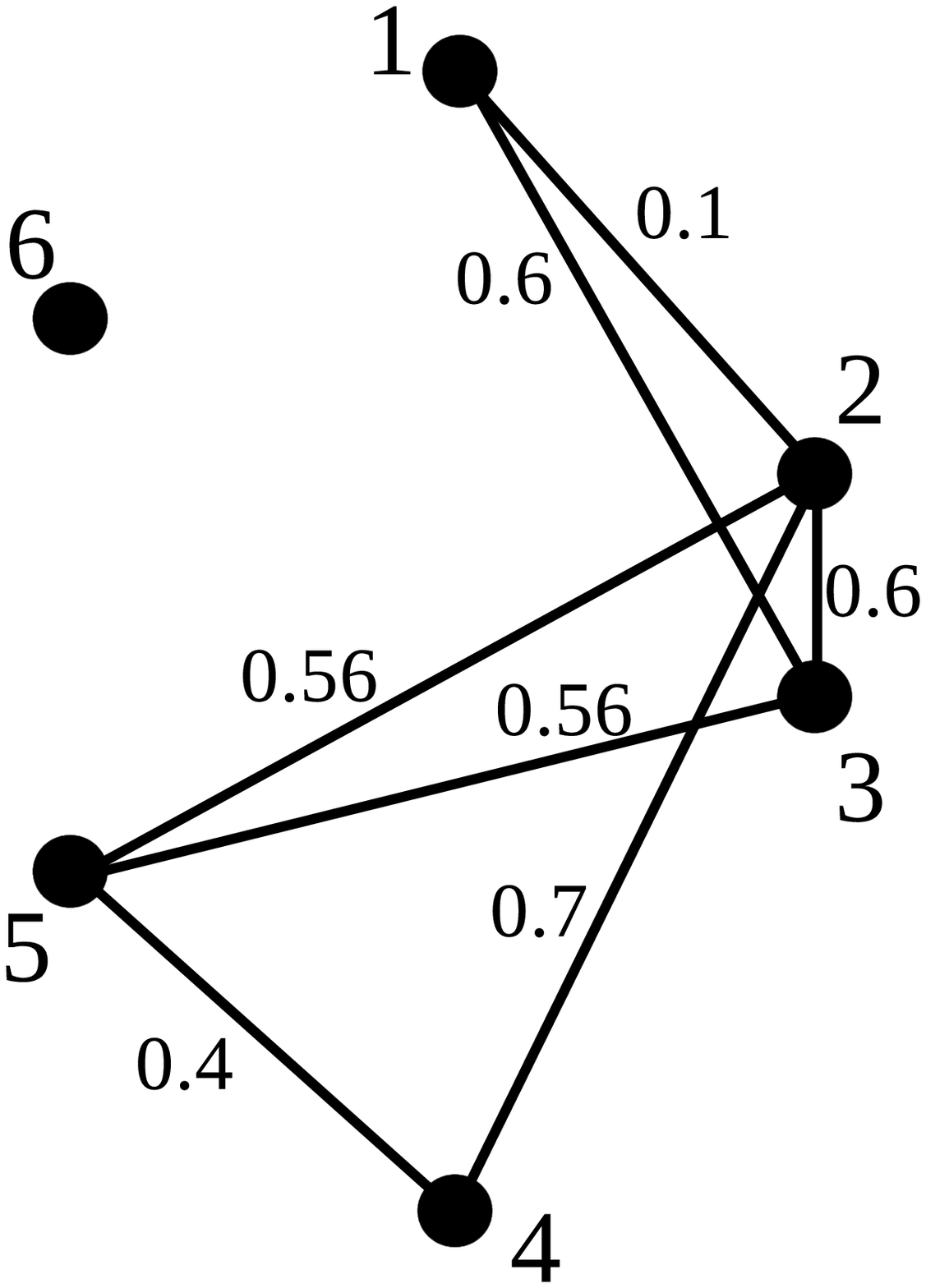} &
\includegraphics[width=0.21\columnwidth]{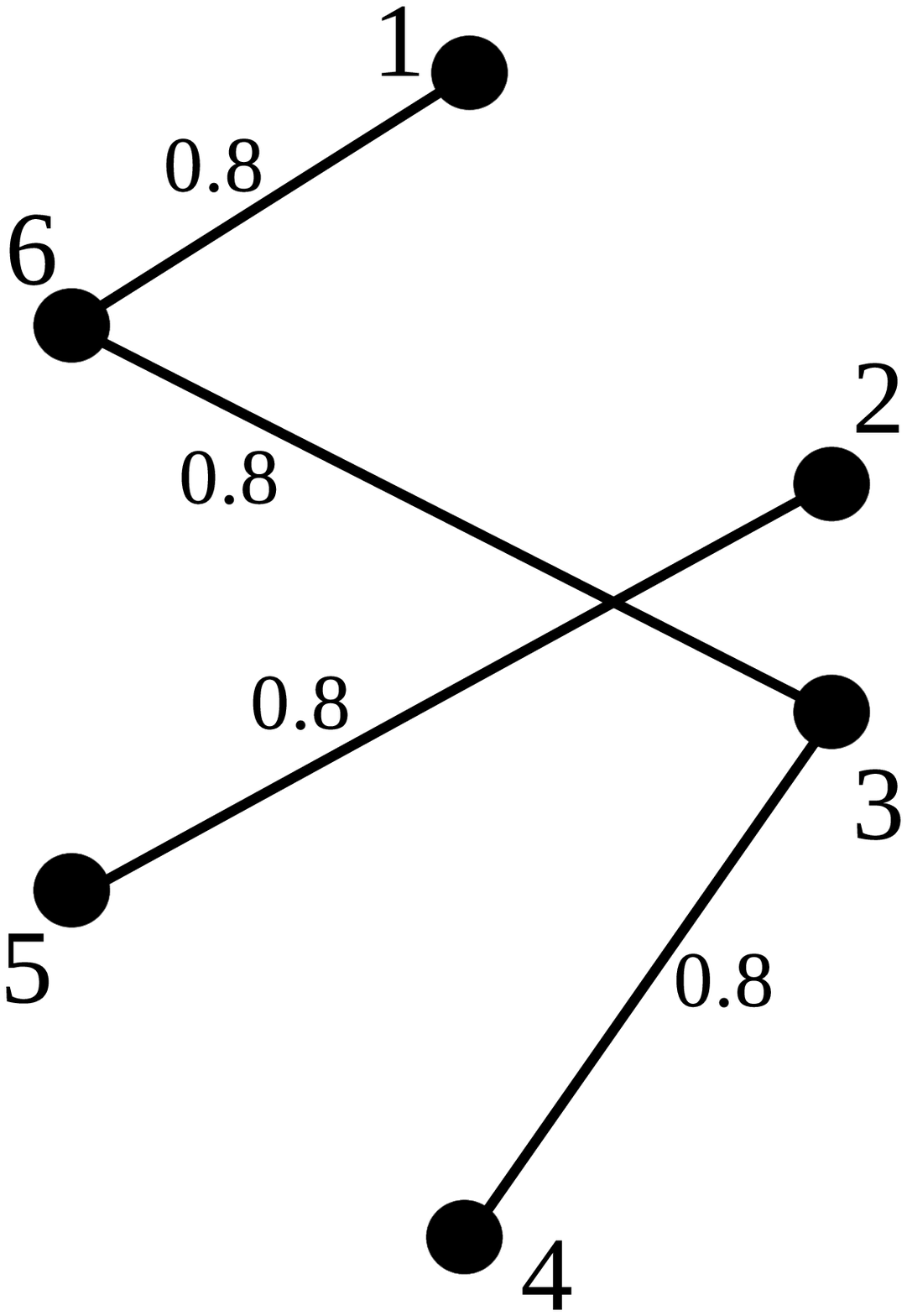} &
\includegraphics[width=0.21\columnwidth]{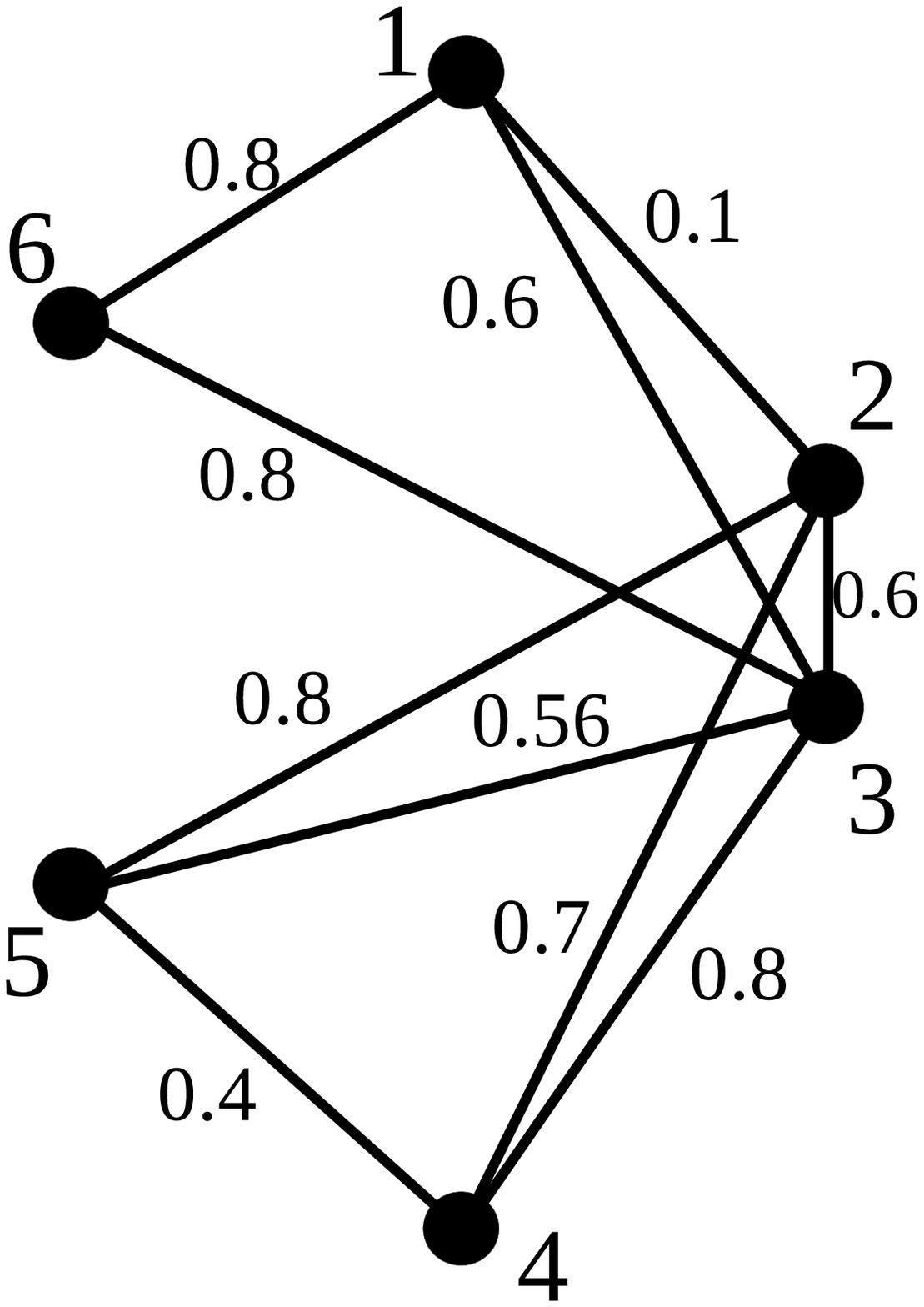}\\
(a) $wV$ & (b) $c(P-X)$ & (c) $w V + c(P-X)$
\end{tabular}
\end{center}  
\caption{Example of plus operator
for two sets with possibilities $wV$ and $c(P-X)$.}
\label{fig:P+X}
\end{figure}

\section{Set-based particle swarm optimization with memory state}
Set-based particle swarm optimization with memory state
(SPSOMS) decides the position based on the previous position.

The coefficient and set with possibility are multiplied as follows:
\begin{eqnarray}
w V = \{ e / p'(e) \mid e \in E\}
\end{eqnarray}
where
\begin{eqnarray}
p'(e) = \left \{
\begin{array}{ll}
1 &\;\; ({w} \times p(e) > 1) \\
{w} \times p(e) &\;\; ({\rm otherwise})
\end{array}
\right.\nonumber
\end{eqnarray}

For example,
we show the multiplication operator of coefficient and set
with possibility in Fig. \ref{fig:wV}.
If the coefficient and set with possibility are $w=0.8$ and
$V_i =$ \{(1, 2)/0.125, (1, 3)/0.75, (2, 3)/0.75, (2, 4)/0.875,
(2, 5)/0.7, (3, 5)/0.7, (4, 5)/0.5\},
then
$w V_i =$ \{(1, 2)/0.1, (1, 3)/0.6, (2, 3)/0.6, (2, 4)/0.7,
(2,5)/0.56, (3,5)/0.56, (4,5)/0.4\}.

The minus operator is defined as follows:
%
%
\begin{equation}
P - X = \{ e \mid e \in P \;\;{\rm and}\;\; e \notin X \}
\end{equation}

\begin{figure}[htb]
\begin{center}
\begin{tabular}{ccc}
\includegraphics[width=0.21\columnwidth]{K.eps} &
\includegraphics[width=0.21\columnwidth]{X.eps} &
\includegraphics[width=0.21\columnwidth]{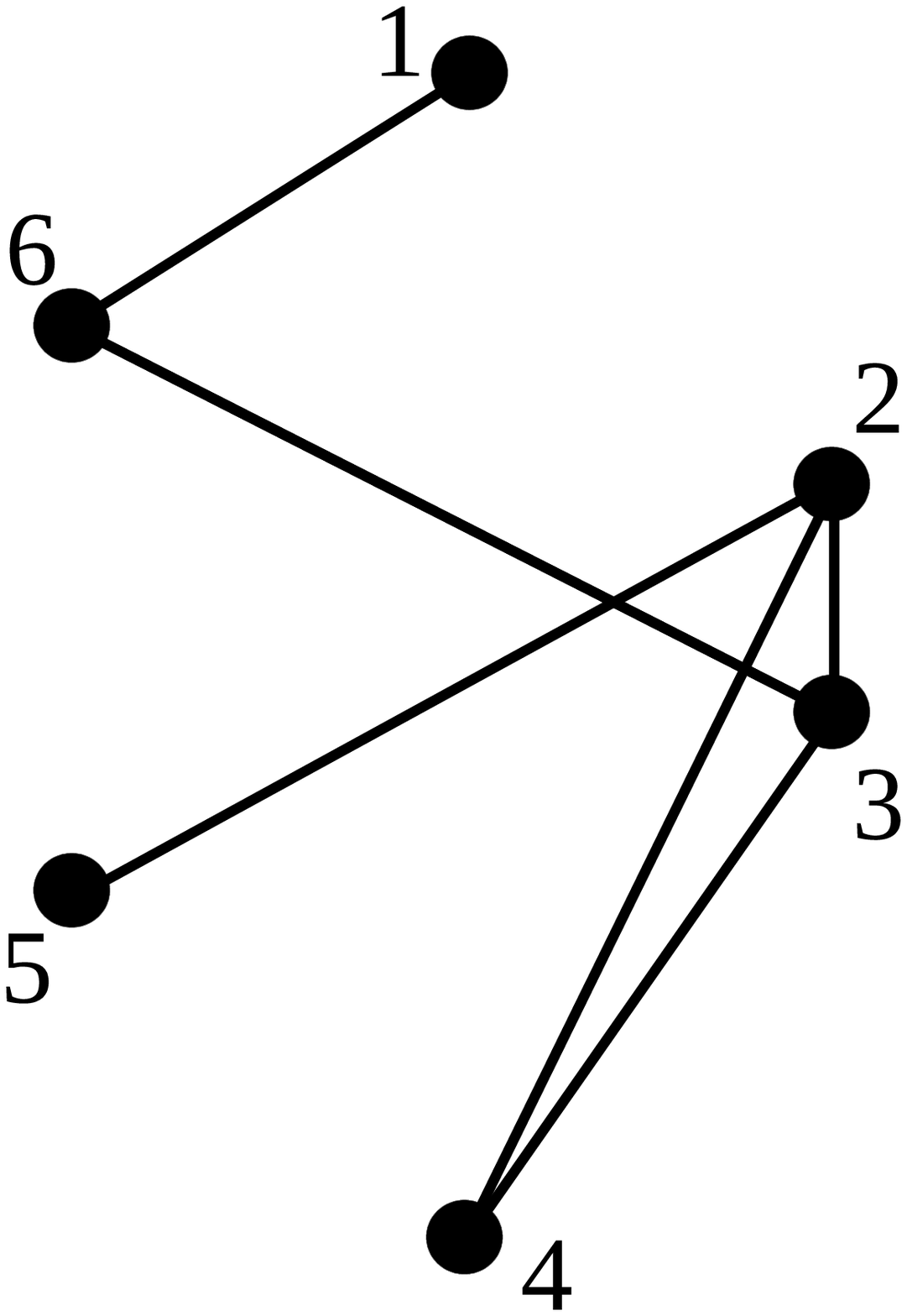}\\
(a) $K$ & (b) $X$ & (c) $L$
\end{tabular}
\end{center}
\caption{Example of generation $L (K-X)$}
\label{fig:Kp}
\end{figure}

For example, we show the minus operator in Fig. \ref{fig:P-X}.
If $P=$ \{(1,2), (1,6), (2,5), (3,4), (3,6), (4,5)\} and
$X=$ \{(1,2), (1,3), (2,6), (3,5), (4,5), (4,6)\} are given,
then we have $P-X=$ \{(1,6), (2,5), (3,4), (3,6)\}.

The coefficient and set are multiplied as follows:
\begin{eqnarray}
c E' = \{ e / p''(e) \mid e \in E\}
\end{eqnarray}
\begin{eqnarray}
p''(e) = \left \{
\begin{array}{cl}
1 \;\;& (e \in E' \;{\rm and}\; c > 1) \\
c \;\;& (e \in E' \;{\rm and}\; 0 \leq c \leq 1)\\
0 \;\;& (e \notin E')
\end{array}
\right.  \nonumber
\end{eqnarray}
where $E'$ is a subset of the universal set $E$ and
$c$ is a coefficient.
For example, we illustrate the multiplication operator of the coefficient
and set in Fig. \ref{fig:cpx}.
If the coefficient and set are $c=$ 0.8 and ($P-X$) = $\{(1,6), (2,5), (3,4), (3,6)\}$,
then we have $c(P-X)$ = $\{(1,6)/0.8, (2,5)/0.8, (3,4)/0.8, (3,6)/0.8\}$.

\begin{figure}[htb]
\begin{center}
\begin{tabular}{ccc}
\includegraphics[width=0.21\textwidth]{X.eps} & &
\includegraphics[width=0.21\textwidth]{Kp.eps} \\
(a) $X$ & & (b) $L$ \\
\includegraphics[width=0.21\textwidth]{X6.eps} &
\includegraphics[width=0.21\textwidth]{X61.eps} &
\includegraphics[width=0.21\textwidth]{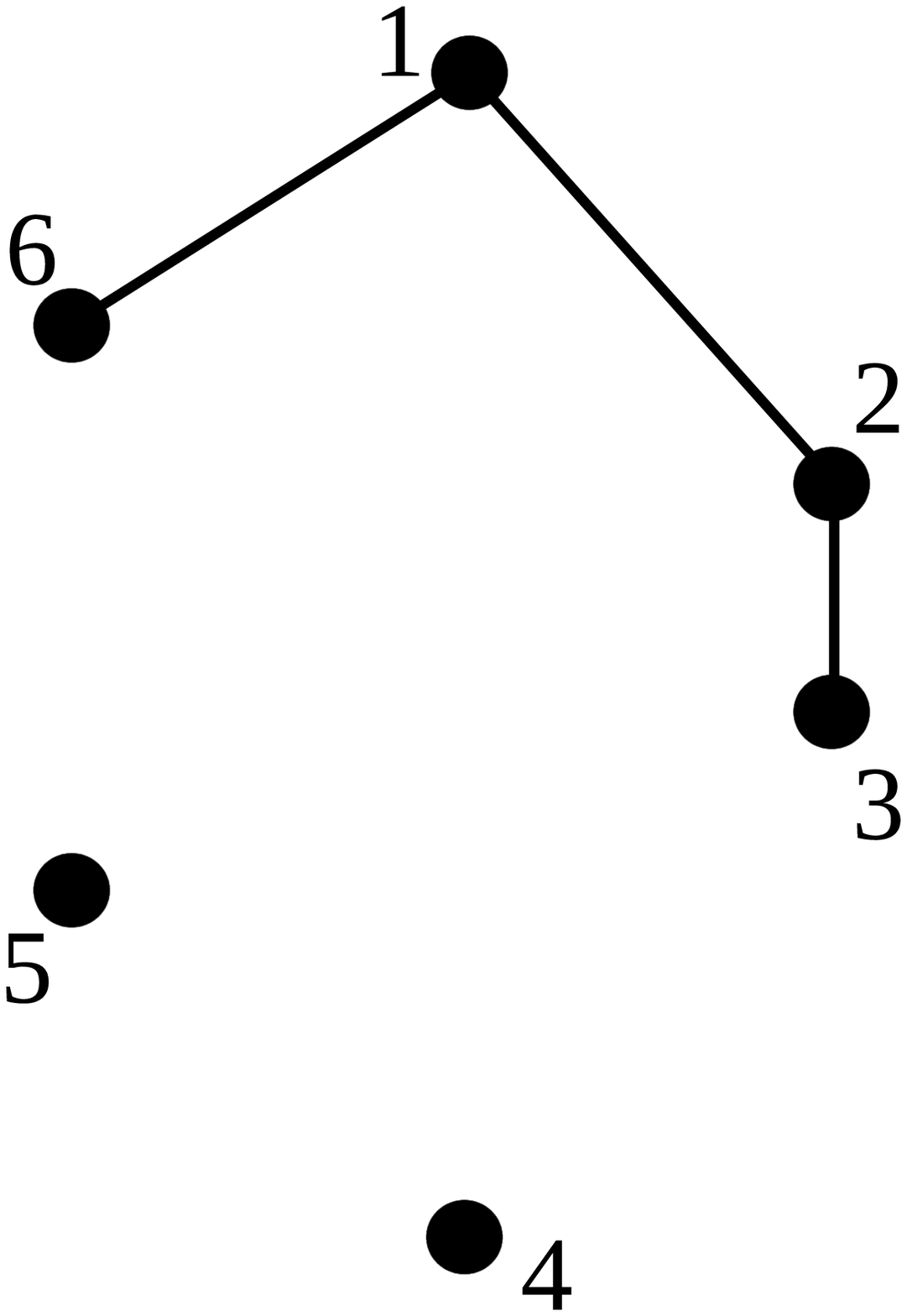} \\
(c) (1,6) in $L$ & (d) (1,2) from $X$ & (e) (2,3) in $L$\\
\includegraphics[width=0.21\textwidth]{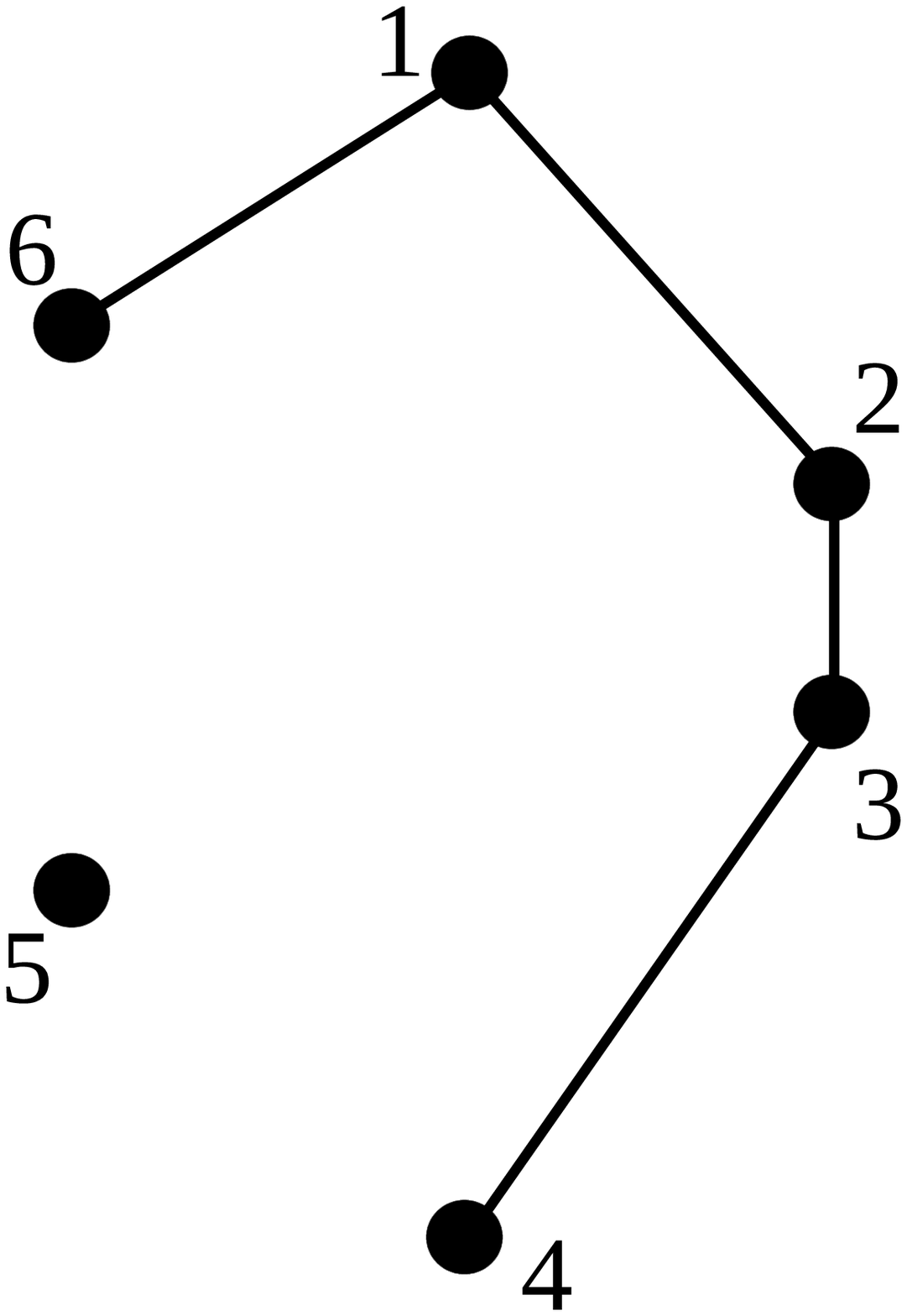} &
\includegraphics[width=0.21\textwidth]{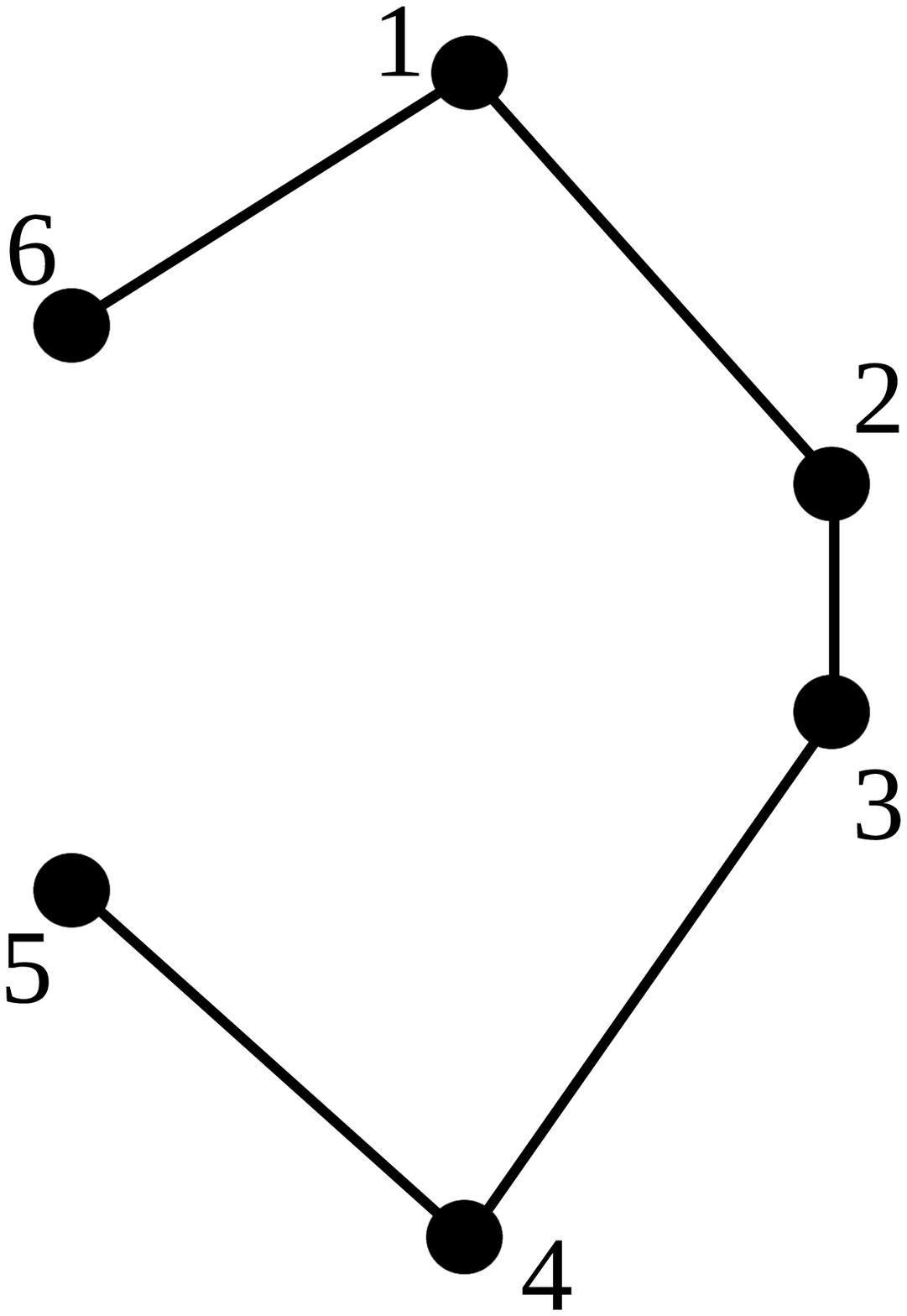} &
\includegraphics[width=0.21\textwidth]{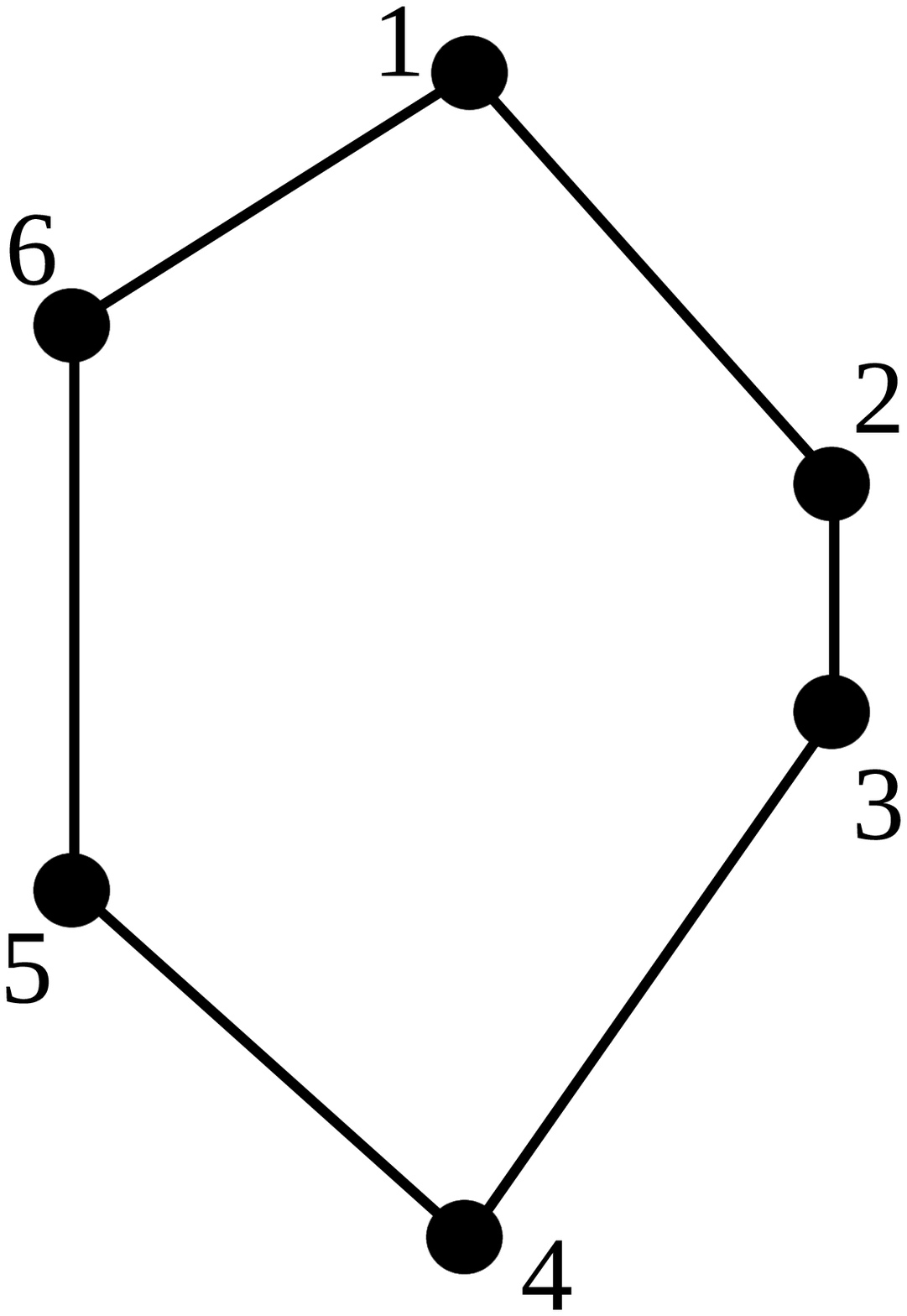} \\
(f) (3,4) in $L$ & (g) (4,5) (shortest) & (h) (5,6) (shortest) \\
\end{tabular}
\end{center}
\caption{Example of position update procedure in SPSOMS}
\label{SPSOSMgenX}
\end{figure}

For the plus operator,
two sets with possibilities are added as follows:
\begin{equation}
V_1 + V_2 = \{ e / {\rm max}(p_1(e), p_2(e)) \mid e \in E \}
\end{equation}
where $V_1$ = \{$e/p_1(e) \mid e \in E\}$
and $V_2$ = \{$ e/p_2(e) \mid e \in E\}$
are defined on universal set $E$.
For example, we illustrate the plus operator
of two sets with possibilities
in Fig. \ref{fig:P+X}.
If the sets with possibility are
$w V =$ \{(1,2)/0.1, (1,3)/0.6, (2,3)/0.6, (2,4)/0.7, (2,5)/0.56, (3,5)/0.56, (4,5)/0.4\}
and $c(P-X) =$ \{(1,6)/0.8, (2,5)/0.8, (3,4)/0.8, (3,6)/0.8\}, 
then we have $w V + c(P-X) =$ \{(1,2)/0.1, (1,3)/0.6, (1,6)/0.8, (2,3)/0.6, (2,4)/0.7,
(2,5)/0.8, (3,4)/0.8, (3,5)/0.56, (3,6)/0.8, (4,5)/0.4\}.

The position in SPSOMS is updated as follows:
\begin{equation}
X_i^{j,k+1}  = \left\{
\begin{array}{ll}
\{ e \mid  d(e \in {L_i}^j \; {\rm and} \; e \in \Omega^j ) \}
& ({L_i}^j \in \Omega^j) \\
\{e \mid  d(e \in X_i^{j,k} \; {\rm and}\;e \in \Omega^j )\}
& ({L_i}^j \notin \Omega^j \;{\rm and}\; X_i^{j,k} \in \Omega^j)\\
\{e \mid d(e \in \Omega^j)\}
& ({\rm otherwise}) 
\end{array}
\right.
\end{equation}
where $d(*)$ selects the shortest path and
$\Omega^j$ is the selectable set of $j$-th dimension.

$L$ is defined as follows:
\begin{equation}
L = \{ e \mid e \in K ~ {\rm and} ~ e \notin X\}
\end{equation}
where $L$ is same as $K - X$.
For example,
we explain the minus operator of two sets in Fig. \ref{fig:Kp}.
If the sets are 
$K$ = \{(1,3), (1,6), (2,3), (2,4), (2,5), (3,4), (3,5), (3,6)\} and
$X$ = \{(1,2), (1,3), (2,6), (3,5), (4,5), (4,6)\},
then we have $L$ = $\{$(1,6), (2,3), (2,4), (2,5), (3,4), (3,6)\}.

We show the construction concept of SPSOMS in Fig. \ref{SPSOSMgenX}.
We assume that sets $X$ = \{(1,2), (1,3), (2,6), (3,5), (4,5), (4,6)\} and
$L$ = $\{$(1,6), (2,3), (2,4), (2,5), (3,4), (3,6)\} in (a) and (b),
respectively.
(c) selected element (1,6) in $L$,
(d) selected element (1,2) in $X$,
(e) selected element (2,3) in $L$,
(f) selected element (3,4) in $L$,
(g) selected element (4,5) as the shortest path,
and (h) selected element (5,6) as the shortest path
are illustrated.

\begin{table}[htp]
\caption{Results of TSP for each algorithm}
\label{tab:result}
\begin{center}
	\begin{tabular}{lr|rrrrrr}\hline\hline
Name    &Optimal solution& & MMAS & SPSO & \ \ SPSOMS\\\hline
eil51	&426.00&Best&426.00&426.00&426.00\\
	&&Worst&434.00&427.00&427.00\\
	&&Average&427.35&426.53&426.22\\
	&&SE&0.1266&0.0502&0.0416\\
	&&Opt&13&47&78\\\hline
eil76	&538.00&Best&538.00&538.00&538.00\\
	&&Worst&550.00&539.00&538.00\\
	&&Average&542.15&538.02&538.00\\
	&&SE&0.2375&0.1407&0.0000\\
	&&Opt&11&98&100\\\hline
eil101	&629.00&Best&629.00&629.00&629.00\\
	&&Worst&646.00&630.00&630.00\\
	&&Average&643.80&629.06&629.01\\
	&&SE&0.4467&0.0238&0.0100\\
	&&Opt&3&94&99\\\hline
st70	&675.00&Best&675.00&675.00&675.00\\
	&&Worst&690.00&676.00&676.00\\
	&&Average&680.46&675.36&675.14\\
	&&SE&0.3400&0.0482&0.0348\\
	&&Opt&11&64&86\\\hline
berlin52&7542.00&Best&7542.00&7542.00&7542.00\\
	&&Worst&7902.00&7542.00&7542.00\\
	&&Average&7552.52&7542.00&7542.00\\
	&&SE&4.9056&0.0000&0.0000\\
	&&Opt&95&100&100\\\hline
kroA150&26524.00&Best& \ \ 26525.00 & \ \ 26535.00&26533.00\\
	&&Worst&27213.00&26781.00&26775.00\\
	&&Average&26813.17&26661.55&26651.16\\
	&&SE&14.8919&5.5401&5.1239\\
	&&Opt&29&100&100\\\hline\hline
        \end{tabular}
\end{center}
\end{table}

\section{Numerical experiments}
Experimental results are compared the proposed algorithm (SPSOMS)
to max-min ant system (MMAS)
and set-based particle swarm optimization (SPSO)
for six kinds of traveling salesman problems.
All TSP instances are taken from the TSPLIB benchmark library
\cite{TSPLIB}.
We used TSP instances of eil51, eil76, eil101, st70, berlin52, and kroA150.
In experiments,
10000$n$ solutions are generated
and the population size is same as $n$,
where $n$ is the size of instance.
The maximum iterations are 10000.

The best, the worst, the average, the standard error (SE), 
and the number of obtaining optimal solution (Opt) 
are shown in Table. \ref{tab:result}.
Results are averages of 100 trials for each algorithm.
SPSOMS shows superior outcomes to the existing algorithms in all instances.




\section{Conclusion}
In this paper,
we have presented a novel algorithm of set-based particle swarm optimization
with memory state (SPSOMS) to decide the position
based on the previous position.
It was possible to search effectively for solving traveling salesman problem.
Experimental results were compared SPSOMS to SPSO and MMAS
for traveling salesman problem and
SPSOMS showed superior outcomes.
For the future works,
we will study more effective techniques of the proposed algorithm.
%
%

\end{document}